\documentclass[11pt,letterpaper]{article}
\usepackage[T1]{fontenc}
\usepackage{lmodern,amsmath,amssymb,amsthm,booktabs,graphicx,microtype,xcolor}
\usepackage[margin=1in,top=.92in,bottom=.98in,headheight=14pt]{geometry}
\definecolor{ink}{HTML}{16374D}
\definecolor{link}{HTML}{185F76}
\usepackage[colorlinks=true,allcolors=link,pdfauthor={Jinchen Guan, Kangcheng Deng},pdftitle={Beyond First-Success Stopping: Unbiased Estimation of Pass@k Curves}]{hyperref}
\usepackage{fancyhdr,float,caption}
\floatstyle{ruled}
\newfloat{algorithm}{tbp}{loa}
\floatname{algorithm}{Algorithm}
\newtheorem{theorem}{Theorem}
\newtheorem{proposition}[theorem]{Proposition}

\newcommand{\E}{\mathbb E}
\newcommand{\Prob}{\mathbb P}
\newcommand{\Var}{\operatorname{Var}}
\newcommand{\ind}{\mathbf{1}}
\newcommand{\D}{\mathcal D}

\newcommand{\bin}[2]{\binom{#1}{#2}}
\newcommand{\ax}[1]{\href{https://arxiv.org/abs/#1}{arXiv:#1}}
\newcommand{\doi}[1]{\href{https://doi.org/#1}{doi:#1}}
\newcommand{\smalltab}{\small\renewcommand{\arraystretch}{1.12}}
\begin{document}
\thispagestyle{plain}
\begin{center}
{\LARGE\bfseries Beyond First-Success Stopping:\\[4pt] Unbiased Estimation of Pass@$k$ Curves\par}
\vspace{10pt}
{\large Jinchen Guan\textsuperscript{*}\quad Kangcheng Deng\textsuperscript{*}}\\[2pt]
Fudan University\quad {\small\textsuperscript{*}Equal contribution.}
\end{center}
\begin{abstract}
Repeated sampling can substantially improve the performance of large language models on reasoning and coding tasks. Measuring these gains through the pass@$k$ curve can require millions of generations. Extrapolating from a fitted distribution risks bias. Stopping at the first success preserves unbiasedness but exhausts the budget for every unsolved problem. Can we stop some of these runs early without biasing any point on the curve? We introduce SeqPass, which can continue beyond the first success or stop before observing one. Our Endpoint Coverage theorem gives a sufficient condition for unbiased estimation even when some first-success times are unobservable. The guarantee holds for every problem and every $k$ up to a prescribed horizon, regardless of the prior used to allocate attempts. We quantify how sampling after success reduces variance and derive a sharp variance lower bound for nonnegative unbiased estimates when successes are rare. We replay 25.3 million attempts from 58 public pools. Our uniform-prior policy (U4) rarely stops early on failures alone. At matched expected attempt budgets, it reduces curve RMSE by a median of 64.6\% over a capped dynamic beta-binomial baseline.
\end{abstract}

\section{Introduction}
Two language models with the same first-attempt accuracy can benefit very differently from repeated sampling. One may solve a few coding problems reliably while the other solves a wider range less often. The pass@$k$ curve tracks the expected fraction solved at least once in $k$ independent attempts \cite{brown,schaeffer,levi,chen}. Measuring it directly at large $k$ is expensive.

Fitting a distribution of success rates across problems lets us extrapolate from fewer attempts \cite{kazdan,tironi}, but a poor fit can bias the curve. An alternative is to stop at the first success or a preset limit \cite[Sec.~7.1]{sarkar}. The first success time tells us which budgets sufficed, giving an unbiased estimate at every $k$ up to that limit.

This rule spends the least on problems solved quickly, where more attempts could improve precision at small $k$. It spends the most on problems with no observed success, where stopping early risks missing rare successes. \emph{Can we stop some runs before the first success and extend others beyond it without biasing the curve?}

We propose SeqPass for sequential pass@$k$ estimation. Different histories can end with the same number of attempts and successes. If one history becomes unobservable, another reaching the same \emph{endpoint} can account for its contribution.

\begin{figure}[t]
\centering\includegraphics[width=\linewidth]{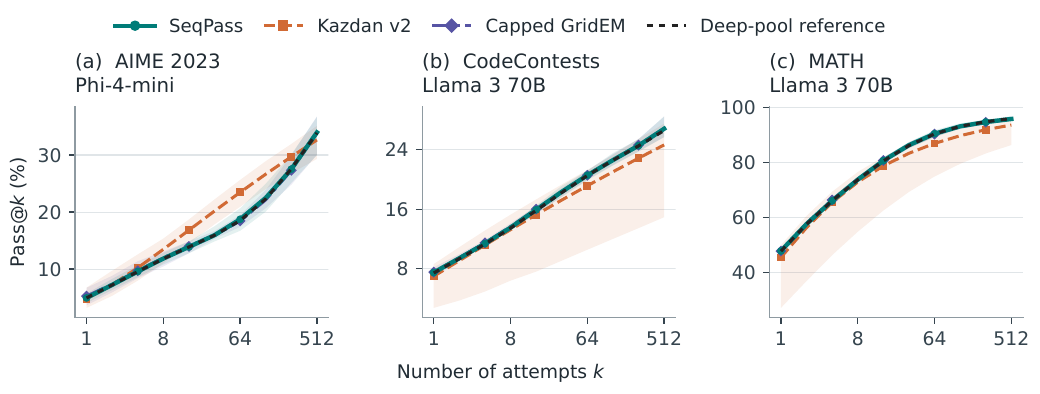}
\caption{The pass@$k$ curve at matched expected attempt budgets ($K=512$). Lines show replay means for three estimators and the finite-pool reference (black). Shading spans the central 80\% of replay estimates. SeqPass uses the uniform-prior policy U4 (Section~\ref{sec:exp}).}\label{fig:teaser}
\end{figure}

\paragraph{Contributions.}
\begin{enumerate}
\setlength{\itemsep}{1pt}\setlength{\parsep}{0pt}\setlength{\topsep}{1pt}
\item \textbf{Endpoint Coverage.} Theorem~\ref{thm:cover} gives a sufficient condition for estimating the entire curve without bias even when some first-success times cannot be observed.
\item \textbf{Sampling under a budget.} We quantify the variance gain from continuing after success and the penalty for stopping after failures. A convex program selects the sampling policy.
\item \textbf{Matched-cost evaluation.} SeqPass with a uniform prior improves on a capped beta-binomial fit but shows no consistent gain over a flexible mixture (Figure~\ref{fig:teaser}, Table~\ref{tab:practical}).
\end{enumerate}

\section{Problem Formulation}
For a fixed question let $X_1,\ldots,X_K$ be independent Bernoulli outcomes with success probability $p$. Write $q=1-p$, $S_t=\sum_{j\le t}X_j$ and $J=\min\{j:X_j=1\}$, with $J=\infty$ on all failures. The target for question $i$ is $f_k(p_i)=1-(1-p_i)^k$. On a fixed list of $m$ questions we estimate $\theta_k=m^{-1}\sum_i f_k(p_i)$. All sampling decisions use past observations and independent randomization. The generator, prompt, decoder and grader stay fixed within a question.

For the stopping time $T\le K$ and estimator $Y_k$, require $\E_pY_k=f_k(p)$ for every $p$. Let $\mu$ be a design distribution, possibly the empirical distribution of fixed question probabilities. Define $A_{tc}=\int\Prob_p(S_t=c)\,d\mu(p)$. For a reporting grid $\D$, with $L=|\D|$, define
\begin{equation}\label{eq:risk}
 V=\frac1L\sum_{k\in\D}\int\Var_p(Y_k)\,d\mu(p),\qquad
 C=\int\E_p T\,d\mu(p).
\end{equation}
For independent question runs and empirical $\mu$, the mean squared error of the benchmark curve averaged over $\D$ is $V/m$. There is no between-question term. We use $\D=\{1,2,4,\ldots,K\}$ for powers of two in experiments. All expectation identities hold on the dense grid. Costs are expectations, so a single run can exceed its budget.

\paragraph{Why adaptive depth is necessary.}
If sampling always stops by $d<K$, the mean of any estimator based on those bits is a polynomial in $p$ of degree at most $d$: average over the algorithm's randomization conditional on $d$ latent bits. Thus it cannot equal $f_K(p)$ for all $p$ \cite{singh,zhang}. SeqPass retains some full-cap trajectories.

\section{SeqPass}
SeqPass draws a success threshold schedule and a failure deadline for each problem. The \emph{endpoint} $z=(T,S_T)$ records the number of attempts and successes at stopping. SeqPass uses this pair and the known sampling policy to estimate all $k\le K$ in one run.

\subsection{Adaptive Success-Threshold Sampling}\label{sec:mon}
Let $h_0=K$, $h_K=0$ and $K\ge h_1\ge\cdots\ge h_{K-1}\ge1$ be integers. Stop at the first $t\ge1$ with $S_t\ge h_t$. A fixed threshold $r$ stops at the $r$th success or the cap. A two-level rule $(b,i,j)$ uses $i$ for $t<b$ and $j\le i$ thereafter, until the cap.

\begin{proposition}[Endpoint estimator]\label{p:end}
At an attainable endpoint $(t,c)$ put $e=\ind\{c=h_{t-1}\}$. The following estimate is unbiased for every $k\le K$:
\begin{equation}\label{eq:end}
 U_{t,c,k}=
 \begin{cases}
 1-\bin{t-c}{k}/\bin{t-e}{k},&k<t,\\
 \ind\{c>0\},&k\ge t .
 \end{cases}
\end{equation}
For each fixed schedule it has minimum variance among all unbiased estimates based on the stopped experiment.
\end{proposition}
\emph{Proof in Appendix~\ref{app:proofs}.}
The flag $e$ distinguishes forced final successes from unrestricted endpoints. Conditioning the first-hit indicator on the endpoint uses all observed successes, rather than only the first one.

\subsection{Unbiased Estimation under Endpoint Coverage}\label{sec:stop}
\begin{figure}[t]
\centering\includegraphics[width=.98\linewidth]{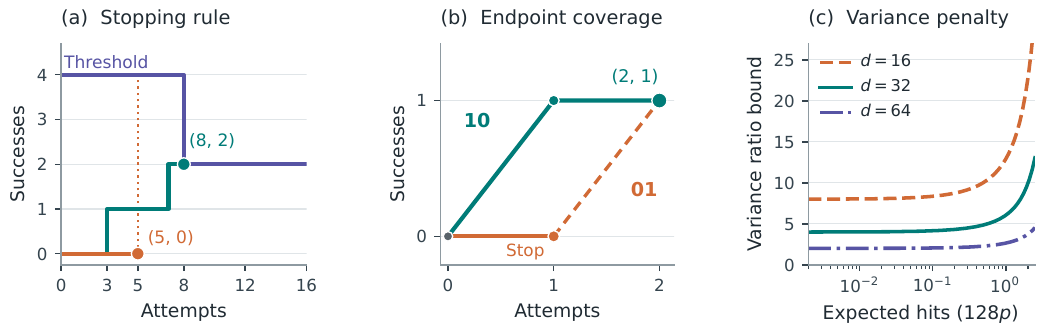}
\caption{\textbf{Stopping and endpoint coverage.} (a) The success threshold drops from four to two at $t=8$, with deadline $d=5$. (b) With $K=2,d=1$, the dashed step is unobserved. The visible path $10$ represents both orderings with one success. (c) The bound in \eqref{eq:rare} relative to the full-depth hit variance tends to $128/d$ as $p$ approaches zero.}\label{fig:stop}
\end{figure}

A success threshold alone spends $K$ attempts on every all-failure path. Add a deadline $d\le K$ that ends the run if the first $d$ attempts all fail (Figure~\ref{fig:stop}a). Otherwise, follow the original schedule. Can we still account for a first success that would have occurred after $d$?

Consider $K=2$ and $d=1$. Stop on an initial failure and otherwise take both draws. The sequence $01$ is now unobservable, but $10$ reaches the same endpoint $(2,1)$ and has the same probability $p(1-p)$ (Figure~\ref{fig:stop}b). Assigning pass@2 estimates $0,2,1$ to $0,10,11$ gives mean $2p(1-p)+p^2=f_2(p)$. The endpoint remains covered even though a first hit on draw two is never observed.

Draw $(h,d)$ with weights $w_{hd}$ and schedule marginal $\alpha_h=\sum_d w_{hd}$. For $z=(t,c)$ with $c>0$, let $L_{hz}(u)$ be the fraction of the $\bin tc$ binary strings with $c$ successes in $t$ draws that end at $z$ under $h$ without a deadline and have their first success by $u$ (Appendix~\ref{app:enddetails}). Define
\[
 a_{zk}=\sum_h\alpha_h L_{hz}(k),\qquad b_z=\sum_{h,d}w_{hd}L_{hz}(d).
\]
Conditional on $S_t=c$, $a_{zk}$ measures the contribution to pass@$k$ at $z$ without a deadline and $b_z$ measures the chance of observing $z$ with the deadline.

\begin{theorem}[Endpoint Coverage]\label{thm:cover}
Suppose every positive endpoint contributing without a deadline remains observable:
\[
   a_{zK}>0\ \Longrightarrow\ b_z>0.
\]
SeqPass returns $Y_k=a_{zk}/b_z$ at a positive endpoint and zero if no success is observed. Then $\E_p Y_k=f_k(p)$ for every $p$ and all $k\le K$ simultaneously. On a uniformly permuted pool of size $N\ge K$ with $s$ successes, $\E Y_k=1-\bin{N-s}k/\bin Nk$.
\end{theorem}
The endpoint probability $b_z\Prob(S_t=c)$ cancels the denominator. Since $a_{zk}\le a_{zK}$, one coverage check suffices for all $k$ (proof in Appendix~\ref{app:proofs}). For a fixed $h_t\ge2$ before $K$, every positive endpoint admits a first hit on draw one, so any $d\ge1$ suffices.

\paragraph{Why endpoint coverage matters.}
Let $s_j=\Prob(D\ge j)$ for the random deadline $D$. First-hit inverse probability weighting (IPW) returns $\ind\{J\le k\}/s_J$ if $J\le D$ and zero otherwise. It requires $s_j>0$ for every relevant first-hit time $j$. With independent schedules and deadlines and positive survival, conditioning IPW on the endpoint gives SeqPass and cannot increase variance. Theorem~\ref{thm:cover} also covers the example with $s_2=0$, where direct first-hit IPW fails (Appendix~\ref{app:enddetails}).

\subsection{Cost-Constrained Policy Optimization}
For positive $z=(t,c)$ set $P_z=A_{tc}$. The integrated risk of Theorem~\ref{thm:cover} is
\begin{equation}\label{eq:convex}
 \sum_z P_z\frac{\sum_{k\in\D}a_{zk}^2}{L b_z}
 -\frac1L\sum_{k\in\D}\E_\mu[f_k(p)^2].
\end{equation}
The objective is convex in $w$ by the quadratic-over-linear perspective \cite{boyd}, with zero contribution at unused endpoints. The cost of $(h,d)$ is $dA_{d0}+\sum_z tP_zL_{hz}(d)$, linear after mixing. The constraint $a_{zK}\le M b_z$ enforces endpoint coverage and bounds every estimate by $M$ without clipping. The prior guides only the offline optimization (Algorithm~\ref{alg:seqpass}).

\begin{algorithm}[htbp]
\caption{SeqPass with endpoint coverage for one problem}\label{alg:seqpass}
\small
\textbf{Inputs.} Horizon $K$, grid $\D$, frozen weights $w_{hd}$, generator and binary grader.\par
\textbf{Precompute once.} Compute $a_{zk},b_z$ from $w$. If any $a_{zK}>0$ has $b_z=0$, reject the policy.
For each $b_z>0$, store $v_z=(a_{zk}/b_z)_{k\in\D}$.\par
\textbf{1.} Draw $(h,d)\sim w$ and set $c=0$.\par
\textbf{2.} For $t=1,\ldots,K$:\par
\hspace*{1em}Generate and grade a fresh attempt. Add the binary grade to $c$.\par
\hspace*{1em}\textbf{If} $t=d$ and $c=0$, return the zero vector and cost incurred.\par
\hspace*{1em}\textbf{If} $c\ge h_t$, return $v_{(t,c)}$ and cost incurred.\par
\textbf{Output.} All estimates on $\D$ and the realized cost. Since $h_K=0$ and $d\le K$, the loop always returns.
\end{algorithm}

\section{Theoretical Analysis}
\subsection{Additive Variance Reduction}
The first-success plan has cost $C_0=\sum_{t=0}^{K-1}A_{t0}$ and risk $V_0=L^{-1}\sum_{k\in\D}\int(q^k-q^{2k})\,d\mu$. A plan continues at a positive state $(t,c)$ when $c<h_t$. Put $x_{tc}=\Prob(h_t>c)$ under the initial lottery. All positive-state sums have $1\le c\le t<K$; proofs are in Appendix~\ref{app:proofs}.

\begin{theorem}[Local variance reduction]\label{thm:cell}
For a lottery with the schedule retained, costs and risks satisfy
\begin{align}
 C&=C_0+\sum_{tc}x_{tc}A_{tc},\qquad
 V=V_0-\sum_{tc}x_{tc}G_{tc},\label{eq:add}\\
 G_{tc}&=\frac{A_{t+1,c}}{L}\frac{c(t+1-c)}{(t+1)^2}
 \sum_{\substack{k\in\D\\ k\le t}}
 \left(\frac{\bin{t-c}{k-1}}{\bin tk}\right)^2 .\label{eq:gain}
\end{align}
The identities also hold for a uniform permutation of a fixed binary pool with the corresponding count probabilities and first-hit risk.
\end{theorem}
Each opened state costs $A_{tc}$ and reduces variance by $G_{tc}\ge0$, giving the marginal value of additional attempts (Appendix~\ref{app:stateopt} gives the beta and token variants).

\subsection{Two-Level Approximation Guarantees}\label{sec:bound}
Let $V_*(B)$ and $V_2(B)$ be the minimum risks over randomized monotone and two-level schedules of expected cost at most $B$, with schedule identity retained and no failure deadlines. For any $\lambda\ge0$, set $W_{tc}=G_{tc}-\lambda A_{tc}$.

\begin{theorem}[A bound without optimizing over schedules]\label{thm:gap}
Let a feasible two-level lottery have risk $U$, cost $C\le B$ and continuation probabilities $x$. Put $Z_{tc}=[\sum_{s=c}^t W_{sc}]_+$, with $Z_{c-1,c}=0$ and $[u]_+=\max(u,0)$. Then
\begin{equation}\label{eq:bound}
 0\le V_2(B)-V_*(B)\le U-V_*(B)
 \le \lambda(B-C)+\sum_{tc}[Z_{tc}-Z_{t-1,c}]_+-\sum_{tc}x_{tc}W_{tc}.
\end{equation}
\end{theorem}
This bound needs count probabilities, the proposed lottery and a price, not enumeration of competing schedules. Outward-rounded certificates under $\mathrm{Beta}(1,1)$ give $V_2(B)\le1.10V_*(B)$ for $B\in[C_0,K]$ at $K=128,256,512$. But under $\mathrm{Beta}(1,5)$ at $K=512$ and the second-success budget, the excess exceeds 11.35\%. This concerns optima for each prior and budget, not a frozen policy after distribution shift. See Appendix~\ref{app:cert} for certificates and the counterexample, and Appendix~\ref{app:mom} for moment bounds.

\subsection{Rare-Success Variance Lower Bound}
\begin{theorem}[Rare successes]\label{thm:rare}
For any bounded-horizon sampling rule, let $D$ be the stopping time it would choose on the all-failure sequence using the same random coins. Assume $\E D>0$. Every nonnegative pointwise unbiased estimate satisfies, for $0<p<1$,
\begin{equation}\label{eq:rare}
 \Var_p(Y_k)\ \ge\ f_k(p)^2\left(\frac1{1-\E q^D}-1\right),
 \qquad \liminf_{p\downarrow0}\frac{\Var_p(Y_k)}p\ge\frac{k^2}{\E D}.
\end{equation}
For fixed $h_t\ge2$ before $K$ and an independent random deadline, the endpoint estimator attains the leading constant for every $k$.
\end{theorem}
At $k=K$, the leading variance ratio relative to a full-cap hit indicator is at least $K/\E D$ (Figure~\ref{fig:stop}c). When $\Prob(D<K)>0$, the probability of observing a hit is less than $f_K(p)$ for $0<p<1$. Consequently nonnegative unbiased estimators must allow values above one; clipping invalidates the guarantee.

\section{Experiments}
\subsection{Experimental Setup}\label{sec:exp}
\paragraph{Data.}
We replay 58 public model--benchmark--configuration pools with 28,629 question records and 25,322,464 recorded attempts: AIME, HMMT, GPQA \cite{rein}, LiveCodeBench \cite{lcb}, MATH \cite{hendrycks}, GSM8K/Platinum \cite{cobbe,platinum}, MiniF2F-MATH \cite{minif2f} and CodeContests \cite{alphacode}. Models include GPT-OSS-20B \cite{gptoss}, Qwen3 \cite{qwen3}, and Llama 3 70B Instruct \cite{llama3}; nine additional deep Large Language Monkeys pools contain 10,000 attempts per question \cite{brown}. We use $K=64,128,256,512$ with pool depth $N\ge2K$ (108 pool--depth settings; 60 record output-token lengths). All questions and published labels are retained. For $s_i$ successes among $N$ released samples, the shared finite-pool reference is $\theta_{k,N}=m^{-1}\sum_i(1-\bin{N-s_i}k/\bin Nk)$, not the unknown population curve. No new responses are generated.

\paragraph{SeqPass policies.}
U4 uses a uniform working prior; Z4 uses a half atom at zero plus half uniform. Both target the expected cost of four-success stopping under their respective priors. U2/U8 substitute second/eighth-success budgets. The policy bank, frozen weights and endpoint cap $M=32$ are specified in Appendix~\ref{app:policy}. Weights are fixed before replay, but historical outcomes informed design choices: this is retrospective evaluation, not an independent preregistered test.

\paragraph{Baselines.}
We reproduce Kazdan et al.'s NeurIPS 2026 beta-binomial fitting code and dynamic allocation, capping each question at $K$ (and separately testing uncapped allocation). Uniform Beta uses the same fit with round-robin sampling. Capped GridEM uses Kazdan's acquisition but a flexible 129-point likelihood mixture fit by EM \cite{em}, with no extra information. On a multi-budget subset we also compare independent partial reimplementations of Tironi's beta mixture (uniform/dynamic acquisition, BIC \cite{tironi,bic}) and Zhang's polynomial estimator \cite{zhang}. These are not full author-code reproductions. Full-$K$ combinatorial estimation \cite{chen} supplies the reference design rather than a low-cost extrapolation baseline. Exact implementation choices are in Appendix~\ref{app:protocol}.

\paragraph{Comparison protocol.}
Deployable comparators receive SeqPass's exact expected finite-pool budget, separately for attempts and output tokens; the evaluator uses full-pool costs only for matching, not for policy selection or estimation. All capped methods share the same horizon. Comparator realized mean costs differ from target by at most 0.12\% for U4/Z4; SeqPass's mean realized cost differs by at most 2.22\%. We use 32 independent permutations (or equivalent hypergeometric draws for count-only pools), with shared prefixes where applicable. The curve RMSE is
\[
 R=\frac{10^4}{|\D|}\sum_{k\in\D}\E[(\widehat\theta_k-\theta_{k,N})^2],
 \qquad \mathrm{RMSE}=\sqrt{R},
\]
in percentage points. SeqPass risk is exact; comparator risk is the mean squared replay error. Gain is $100(1-\mathrm{RMSE}_{\mathrm{SeqPass}}/\mathrm{RMSE}_{\rm base})$. We report equally weighted settings, descriptive win counts and matched expected generation cost, not hard cost caps or wall-clock savings. Details and verification are in Appendix~\ref{app:protocol}.

\subsection{Comparison with Deployable Baselines}\label{sec:results}
\begin{table}[t]
\centering\smalltab
\caption{SeqPass versus deployable baselines. Median RMSE gain (\%) and wins over settings at matched expected cost. Negative numbers favor the comparator. Each policy is evaluated at its own cost, and the 108 attempt settings include the 27 additional count-only settings.}\label{tab:practical}
\begin{tabular}{llrrr}\toprule
Policy & Cost & Kazdan v2 (capped) & Uniform Beta & Capped GridEM\\\midrule
U4 & Attempts & $+64.60$ (101/108)&$+44.62$ (102/108)&$-0.14$ (51/108)\\
U4 & Tokens & $+69.71$ (57/60)&$+43.71$ (57/60)&$+0.21$ (32/60)\\
Z4 & Attempts & $+59.99$ (102/108)&$+42.31$ (99/108)&$-17.28$ (32/108)\\
Z4 & Tokens & $+63.39$ (56/60)&$+39.28$ (56/60)&$-16.36$ (15/60)\\\bottomrule
\end{tabular}
\end{table}

Table~\ref{tab:practical} establishes the main result: at matched expected attempts, U4 reduces RMSE by a median of 64.60\% relative to capped Kazdan (101/108 wins), and by 69.71\% at matched output tokens (57/60). U4 also improves on Uniform Beta. Against Capped GridEM, U4 has near-zero median gains, while Z4 is worse at both cost metrics. Figure~\ref{fig:teaser} illustrates how a direct estimate tracks the deep reference when a fitted single beta misses its shape. The unrestricted mixture can be competitive in RMSE, but does not supply pointwise unbiasedness. We claim a distinct bias--variance operating point, not uniform accuracy dominance.

Monte Carlo uncertainty and overlapping pools limit inference from small differences or raw win counts. Only 4/108 attempts and 1/60 token comparisons with GridEM have a nominal 90\% within-setting MSE interval whose lower endpoint exceeds U4's exact risk, versus 84/108 and 52/60 against Kazdan. The full gain distributions and sensitivity results are in Appendix~\ref{app:extraresults}.

\subsection{Scaling and Budget Sensitivity}
\begin{table}[b]
\centering\smalltab
\caption{SeqPass U4 at matched expected attempts: median RMSE gain (\%, wins). K=256 and 512 include all eligible real pools, not only the multi-budget subset.}\label{tab:scaling}
\begin{tabular}{rrrrr}\toprule
$K$ & Settings & Kazdan v2 & Uniform Beta & Capped GridEM\\\midrule
64 &16 &$+88.45$ (16)&$+53.40$ (16)&$-2.27$ (4)\\
128&42 &$+67.69$ (37)&$+43.37$ (38)&$-1.23$ (19)\\
256&25 &$+48.26$ (24)&$+44.41$ (24)&$-0.15$ (12)\\
512&25 &$+53.46$ (24)&$+44.93$ (24)&$+4.07$ (16)\\\bottomrule
\end{tabular}
\end{table}

At $K=256$ and 512, U4's median attempt gains over Kazdan are 48.26\% and 53.46\% (24/25 wins each). GridEM remains competitive: U4 gains 4.07\% at $K=512$ but not at smaller depths (Table~\ref{tab:scaling}). In the separate uncapped sensitivity test, U4 gains a median 58.40\% over Kazdan on the five $K=512$ pools (5/5 wins); Z4 gains 67.45\%. This selected-size sensitivity cannot establish performance on all pools.

\begin{figure}[t]
\centering\includegraphics[width=\linewidth]{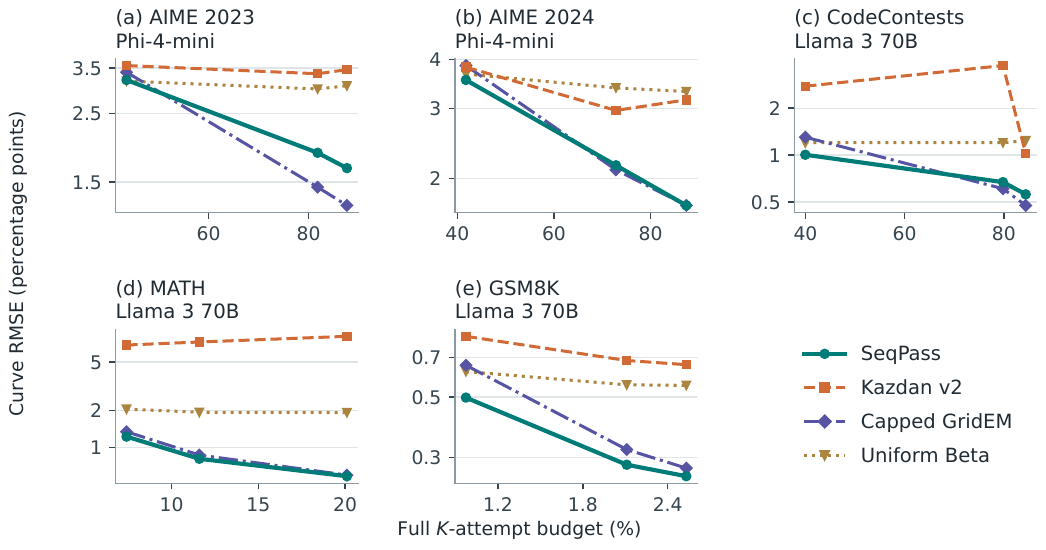}
\caption{Cost--error trade-off for all five multi-budget pools at $K=512$. Each marker corresponds to a separate frozen policy (U2, U4 or U8, ordered by expected cost); the horizontal axis is the fraction of a full-cap attempt evaluation. Practical comparators share that expected global cost, up to rounding. The comparison including Tironi and Zhang is in Figure~\ref{fig:frontier}.}\label{fig:frontier_practical}
\end{figure}

We also evaluate all four policies at $K=128,256,512$ on a metadata-selected five-pool panel (15 settings). U2 is competitive with GridEM (median $+8.08\%$, 11/15 wins); U4 and U8 have negative median gains. All four policies have positive median gains against the partial Tironi and Zhang implementations (12 replays per setting; Table~\ref{tab:panel}). Figure~\ref{fig:frontier_practical} compares practical error--cost curves without post-hoc policy selection.

\newpage
\subsection{Conditioning on the Same Trajectories}
How much does conditioning reduce error at a fixed sampling cost? We compare raw first-hit IPW with its conditional expectation in \eqref{eq:rb} on identical draws. Raw IPW ignores the samples collected after the first success.

Conditioning first-hit IPW reduces median RMSE by 52.53\% (U4) and 55.56\% (Z4) across the original 81 attempt settings without changing generation cost (Appendix~\ref{app:oldexp}). Failure deadlines can save draws at zero success rates, but need not help at rare positive rates.

\section{Related Work}
\paragraph{Inference-time scaling.}
Repeated generation improves coverage \cite{brown,schaeffer,levi}; verifier-guided search \cite{snell,morecalls,han}, self-consistency \cite{wang} and adaptive consistency \cite{aggarwal} aim to produce better answers at constrained cost. In contrast, we estimate the success curve of a fixed generator and grader.

\paragraph{Pass@$k$ estimation.}
The fixed-depth subset estimator \cite{chen} cannot directly extrapolate beyond the observed depth. Kazdan et al.\ \cite{kazdan} justify adaptive beta-binomial likelihood under correct specification; Tironi et al.\ \cite{tironi} fit beta mixtures. Singh and Singh \cite{singh} study fixed-depth identification, and Zhang et al.\ \cite{zhang} study minimax error and adaptive revisits. Sarkar and Baichoo \cite[Sec.~7.1]{sarkar} recover the indicator curve at the first hit. SeqPass groups paths by endpoint and permits unobserved first-hit times under Theorem~\ref{thm:cover}.

\paragraph{Sequential estimation.}
Classical sequential estimation \cite{blackwell,degroot,wasan,jung,medin}, conditioning \cite{lehmann}, inverse inclusion weighting \cite{ht} and adaptive sampling \cite{thompson,bowden} motivate our construction. For pass@$k$, SeqPass uses one endpoint coverage check for the whole curve, including when individual first-hit times have zero inclusion probability. Appendix~\ref{app:code} compares implementations.

\section{Discussion and Limitations}
An all-failure pool cannot distinguish $p=0$ from small positive $p$; at $p=1/N$ it is all failures with probability approaching $e^{-1}$. This explains why Z4 is not uniformly preferable and why the observed zero fraction cannot be used as a guaranteed selector. Our i.i.d. guarantees assume a fixed generator, prompt, decoder and grader; correlated generations or grading errors alter the population interpretation. Permutation replay identifies a finite-pool estimand, not the true model curve. We do not independently regrade the public outputs, and output tokens exclude prompts, checking, parallel latency and other overhead. Historical pool overlap and access to prior results preclude claiming independent prospective replication. Extended limitations are in Appendix~\ref{app:full_limits}.

\section{Conclusion}
SeqPass can stop before the first success or continue beyond it while preserving unbiasedness across the pass@$k$ curve. The central condition is endpoint coverage. Different orderings of the same outcomes can represent one another even when a first-hit time is unobservable. Early failure stops can still increase variance on rarely solved problems. Our uniform-prior policy seldom uses them and improves on the capped single-beta estimator, while flexible mixtures remain competitive.

\clearpage
\appendix
\section{Proofs of the main results}\label{app:proofs}
\begin{proof}[Proof of Proposition~\ref{p:end}]
Every previous count is bounded by $S_{t-1}$ and every previous boundary is at least $h_{t-1}$. Thus for $c<h_{t-1}$ all arrangements are possible. For $c=h_{t-1}$ the last bit must equal one, and all arrangements of the preceding $t-1$ bits with $c-1$ successes are possible. Conditional on the endpoint, these arrangements are equiprobable. Equation~\eqref{eq:end} is the conditional mean of $\ind\{J\le k\}$. At a zero endpoint $t=K$, all indicators vanish.

The likelihood of a stopped path is $p^c q^{t-c}$ up to a parameter-free factor. For each failure count $a\in\{0,\ldots,K-1\}$, take the first $t>a$ with $t-a\ge h_t$. Then $1\le t-a\le h_{t-1}$. This gives the unique positive endpoint with $t-c=a$, since $t-a$ increases strictly while $h_t$ never increases. The other endpoint is $(K,0)$. In a linear combination of endpoint probabilities identically zero in $p$, evaluation at zero eliminates the all-failure coefficient. The remaining terms are nonzero multiples of $p^c q^a$ with distinct $a$. Successive division by the smallest remaining power of $q$ and passage to $p=1$ eliminates each coefficient. This proves completeness. Conditioning any unbiased estimator on the sufficient endpoint now gives \eqref{eq:end} and cannot increase its variance.
\end{proof}
\begin{proof}[Proof of Theorem~\ref{thm:cover} (Endpoint Coverage)]
For either sampling model, conditional on $S_t=c$, all $\bin tc$ orderings are equiprobable whenever the count has positive probability. Thus $\Prob(Z=z)=b_z\Prob(S_t=c)$ for a positive observed endpoint $Z=(T,S_T)$. Since $0\le a_{zk}\le a_{zK}$, endpoint coverage implies that $b_z=0$ forces $a_{zk}=0$ for every $k\le K$. Hence
\[
\E Y_k=\sum_{z:b_z>0} \frac{a_{zk}}{b_z}\,b_z\Prob(S_t=c)
=\sum_{z=(t,c):c>0}a_{zk}\Prob(S_t=c)=\Prob(J\le k).
\]
For the last equality, fix $h$ without a failure deadline. Every path with $J\le k$ terminates at exactly one positive endpoint, so the terms with weights $L_{hz}(k)$ partition that event. Averaging over $\alpha_h$ preserves its probability. The probability of no hit by $k$ is $q^k$ for independent draws and $\bin{N-s}k/\bin Nk$ in the finite pool. Taking complements proves both claims.
\end{proof}
\begin{proof}[Proof of Theorem~\ref{thm:cell}]
Fix a schedule. Since the boundary decreases weakly, $S_t<h_t$ implies that all earlier counts are below their boundaries. Summing reach probabilities gives the cost. For the risk, start with first success. Open continuation states in increasing time, and within each row in increasing count. Just before opening $(t,c)$, the endpoint there is unrestricted. This follows because the preceding boundary is at least $c+1$ or the count $c$ at that preceding time is impossible. At $t+1$ the current boundary stops all positive counts.

Consider the change on $S_{t+1}=c$. Paths with $X_{t+1}=0$ used to stop at $(t,c)$, whereas paths with $X_{t+1}=1$ reached $(t+1,c)$ with a forced last success. The new endpoint merges them. Their conditional weights are $(t+1-c)/(t+1)$ and $c/(t+1)$. For $k\le t$ their estimates differ in magnitude by
\[
 \frac{\bin{t-c+1}k-\bin{t-c}k}{\bin tk}
 =\frac{\bin{t-c}{k-1}}{\bin tk}.
\]
For larger $k$ both estimates equal one. Paths newly ending at $(t+1,c+1)$ have a forced final success, so their estimate is unchanged. The variance of the two merged means is exactly the corresponding summand of \eqref{eq:gain}. This proves additivity. Averaging over schedules adds no variance of conditional means because each schedule is unbiased. The argument uses only exchangeability conditional on counts.
\end{proof}
\begin{proof}[Proof of Theorem~\ref{thm:gap}]
For a competing plan $y$ of cost at most $B$, \eqref{eq:add} gives
$U-V(y)\le\lambda(B-C)+\sum_{tc}(y_{tc}-x_{tc})W_{tc}$.
For each $c$ a deterministic plan continues along a prefix of $t=c,\ldots,K-1$. Any prefix sum is bounded by the sum of the positive increments of its positive part. The inequality survives mixing and maximization over competitors.
\end{proof}
\begin{proof}[Proof of Theorem~\ref{thm:rare}]
At $p=0$, nonnegativity and unbiasedness imply a zero output on almost every all-failure run. This remains true on any observed all-failure prefix since its probability is reweighted by $q^D$. The event $H$ of observing a success has probability $1-\E q^D$. Cauchy--Schwarz gives $f_k(p)^2=(\E[Y_k\ind_H])^2\le\E[Y_k^2]\Prob(H)$. The expansions $f_k(p)=kp+O(p^2)$ and $\Prob(H)=p\E D+O(p^2)$ give the limit. For the stated construction, the only positive endpoint with one success is $(K,1)$. It has mass $p q^{K-1}\E D$ and estimate $k/\E D$. All other positive endpoints together have mass $O(p^2)$ and finite, $p$-independent values. This proves sharpness.
\end{proof}
\section{Endpoint Counts and Policy Design Details}\label{app:enddetails}
\paragraph{An example with no early success boundary.}
After at least one hit by $d$, finish all $K$ draws and write $C_K=S_K$. With $H_j(c)=1-\bin{K-c}j/\bin Kj$, report
\begin{equation}\label{eq:ratio}
 Y_k=\begin{cases}
 0,&S_d=0,\\
 H_k(C_K)/H_d(C_K),& S_d>0 .
 \end{cases}
\end{equation}
Given the latent $C_K=c>0$, the probability of observing the full count is exactly $H_d(c)$. The mean conditional on $c$ is therefore $H_k(c)$, also valid for $c=0$. For $K=2,d=1$, the possible observations $0,10,11$ yield $Y_2=0,2,1$, with mean $2p-p^2$. A later success after an initial failure is never seen. Other arrangements with the same total success count supply the missing expectation.

\paragraph{Computing the SeqPass endpoint weights.}
Draw a schedule and deadline jointly, with probabilities $w_{hd}$ and marginal $\alpha_h=\sum_d w_{hd}$. For a positive endpoint $z=(t,c)$ of the uncensored rule $h$, let $\ell_{hzj}$ be the number of compatible length-$t$ strings with $J=j$ divided by $\bin tc$. For an impossible endpoint set all entries to zero. For $1\le j\le t$,
\begin{equation}\label{eq:ell}
 \bin tc\,\ell_{hzj}=
 \begin{cases}
 \bin{t-j}{c-1},&c<h_{t-1},\\
 \ind\{j=t\},&c=h_{t-1}=1,\\
 \bin{t-j-1}{c-2},& c=h_{t-1}\ge2,\ j<t,\\
 0,&\text{otherwise}.
 \end{cases}
\end{equation}
We use zero for impossible choices. These counts follow by placing the remaining successes after $j$, reserving the last position when forced. Let $L_{hz}(u)=\sum_{j\le\min(u,t)}\ell_{hzj}$ and define
\[
 a_{zk}=\sum_h\alpha_h L_{hz}(k),\qquad b_z=\sum_{h,d}w_{hd}L_{hz}(d).
\]
The first quantity describes the uncensored target contribution. The second describes the probability of retaining this endpoint conditional on the count at time $t$.

For a single schedule with $h_t\ge2$ for $t<K$, every positive endpoint permits $J=1$, even the singleton at $K$. Hence any fixed $d\ge1$ works. There remain $K$ positive endpoints and one zero endpoint $(d,0)$. The completeness argument of Proposition~\ref{p:end} still applies. The result concerns this fixed experiment. Randomized deadlines or mixtures may create additional terminal states and lose completeness. Coverage is a sufficient condition for the displayed construction. It is unnecessary to assume that every individual first-hit time can be observed.

\paragraph{Conditional variance reduction.}
Let $s_j=\Prob(D\ge j)$ for the random deadline $D$. If $s_K>0$, the first-hit inverse-probability estimator is $R_k=\ind\{J\le k,J\le D\}/s_J$, evaluated as zero when no hit is observed. Conditional on a positive endpoint its mean is
\begin{equation}\label{eq:rb}
 \E[R_k\mid z]=
 \frac{\sum_{h,d} w_{hd}\sum_{j\le\min(k,d,t)}\ell_{hzj}/s_j}{b_z}.
\end{equation}
This expression is parameter-free. The variance saved is $\E[\Var(R_k\mid Z)]\ge0$. The numerator equals $a_{zk}$ under independent schedule and deadline draws. With dependent draws it may differ. If instead $\Prob(D\ge j\mid h)>0$ for all active schedules and times, using these conditional survival probabilities in $R_k$ gives $a_{zk}/b_z$ upon conditioning. When some survival probabilities vanish, Theorem~\ref{thm:cover} still applies whenever the endpoints have support.

\subsection{Local Gains and Frontier Optimization}\label{app:stateopt}
For $A_{tc}>0$ the gain per additional draw simplifies to
\[
 \frac{G_{tc}}{A_{tc}}=\frac{c\,\E[q\mid S_t=c]}{L(t+1)}
 \sum_{k\in\D,\,k\le t}\left(\frac{\bin{t-c}{k-1}}{\bin tk}\right)^2.
\]
Under $\mathrm{Beta}(\alpha,\beta)$ the conditional failure probability is $(\beta+t-c)/(\alpha+\beta+t)$. The working distribution enters the design through these count probabilities. Computing the estimate itself requires only $t,c$ and the forced-bit flag.

Recall $W_{tc}=G_{tc}-\lambda A_{tc}$. At a fixed price, maximizing the sum of accepted $W_{tc}$ gives a supporting line of the cost--risk frontier. Writing $j=h_t-1$ and padding impossible states by zeros gives the recursion
\[
 D_t(j)=\sum_{c=1}^{\min(j,t)} W_{tc}
        +\max_{\ell\ge j} D_{t-1}(\ell),\qquad D_0(j)=0 .
\]
Each row uses suffix maxima, hence $O(K^2)$ time per price after constructing the gains. For two levels, split the rows at $b$, maximize the early score over $i\ge j$ for each late threshold $j$, and maximize over splits. Prefix sums and suffix maxima again suffice. A cost between adjacent supporting points can be attained by a lottery over the two schedules.

The right side uses only count probabilities, the proposed rule and an arbitrary nonnegative price. A simpler upper bound replaces the increment sum by $\sum_{tc}[W_{tc}]_+$. Both allow token costs by replacing $A_{tc}$ in $W$ with the expected cost of a further completion weighted by reach probability. Appendix~\ref{app:mom} provides a bound using only moments and budget. No distribution-free small relative gap follows from these bounds.

\paragraph{Computing the cost and risk.}
For a beta design, $A_{tc}=\bin tc\mathrm B(\alpha+c,\beta+t-c)/\mathrm B(\alpha,\beta)$. Discrete mixtures use weighted sums. The integrated risk and cost in Eq.~\eqref{eq:convex} are evaluated using the same count probabilities. At zero $a=b=0$, use the continuous feasible perspective contribution of zero.

\section{Detailed Experimental Protocol}\label{app:protocol}
\paragraph{Data and target.}
The 58 pools listed in Section~\ref{sec:exp} comprise 49 original pools and nine additional pools with 10,000 attempts per question. At depth $N\ge1024$ we evaluate all $K=128,256,512$; shallower pools use the largest allowed power of two. Appendix~\ref{app:data} gives sources, versions and inventory. The full-pool subset statistic is unbiased for the i.i.d.\ target if the released attempts are i.i.d.; it is not the unknown true curve.
 
\paragraph{SeqPass.}
U uses a uniform working prior and Z uses a half atom at zero plus a half uniform prior. Each solves \eqref{eq:convex} with the fixed bank of success counts $1,2,4,8,16,K$, first-hit schedules with a mandatory prefix $b\in\{4,8,\ldots,K/2\}$, and two specified two-level schedules per depth (Table~\ref{tab:policies}). Candidate deadlines are $d\in\D$. The optimization enforces coverage and an endpoint cap $M=32$; Appendix~\ref{app:policy} specifies the sufficient linear constraints. The policy uses no evaluation outcomes. As in the original evaluation, the expected cost target under each prior equals that of a fixed fourth-success threshold ($B_4$); we denote the resulting policies U4 and Z4. U2 and U8 substitute the second- and eighth-success costs under the uniform design law. The new weights use the same convex objective and support/cap constraints and are frozen before the new replays. The priors are design choices, not assertions about real success rates. U4 and Z4 reuse the previous weights verbatim. We explored historical versions of these datasets before freezing these designs; this is retrospective evaluation, not a held-out preregistered test.

\paragraph{Deployable comparators.}
\begin{itemize}
\item \textbf{Kazdan (v2).} The official beta-binomial maximum-likelihood fitting functions from the author repository at commit \texttt{5c4edffe} (two parameters, official initialization, bounds and L-BFGS-B settings). We reproduce the dynamic fewest-successes, then fewest-attempts rule with a fixed randomly permuted tie-breaking order. We cap each problem at $K$ and skip ineligible problems, so every charged attempt is real and the baseline is not starved by repeatedly selecting exhausted problems. The fitted beta curve uses the beta-function survival ratio in Algorithm 1 of the accepted NeurIPS 2026 version \cite{kazdan}. We also test the uncapped dynamic allocation up to the available pool depth.
\item \textbf{Uniform Beta.} The same official beta-binomial fit after round-robin sampling, in a randomly permuted problem order. This distinguishes the allocation effect from the estimator.
\item \textbf{Capped GridEM.} Our strengthened practical comparator, using exactly the same dynamic acquisition as capped Kazdan, and fitting a shared nonparametric distribution by EM \cite{em} on 129 fixed success probabilities $p_j=\sin^2(j\pi/256)$, $j=0,\ldots,128$, initialized uniformly and iterated 100 times. This comparator receives no additional test labels or difficulty information. It is an implementation of a standard mixture-likelihood idea, not a claimed novel estimator.
\item \textbf{Tironi mixture.} An independent reimplementation of beta-mixture marginal likelihood plus BIC \cite{bic} over one to four components \cite{tironi}, using three deterministic initializations per component count (rather than the paper's ten and splitting scheme). We use both uniform sampling and dynamic allocation (Adaptive Mixture). This is a paper-inspired approximation, not an author-code reproduction.
\item \textbf{Zhang LP.} An independent floating-point point-estimation implementation of the degree-elevation polynomial program in Appendix E.1 of Zhang et al.\ \cite{zhang} (range penalty at $\delta=.05$). We use uniform sampling and the coefficients for each observed fixed depth, then average and clip the final curve to $[0,1]$. We do not reproduce the paper's rational certificates or adaptive confidence-interval allocation.
\end{itemize}
The conventional full-$K$ combination estimator \cite{chen} provides the high-cost reference design rather than an extrapolation baseline. At fixed depth $n<K$, no estimator based only on those $n$ outcomes can be pointwise unbiased at $K$. Appendix~\ref{app:oracle_new} examines optimized extensions of first-hit stopping \cite{sarkar}.

\paragraph{Matching cost and computing error.}
All capped replay estimators use identical per-problem depth $K$. Before each setting, we compute the exact expected generation cost of the frozen SeqPass policy on the finite pool without using that information in its estimator or sampling rule. We give the other methods that same global budget, a favorable comparison since they can coordinate spending across questions. For attempts they stop at the ceiling of the budget. For tokens they stop immediately after the first completion that reaches the budget, including its complete length. We report actual mean costs and use token cost only when lengths are recorded and nonzero. Costs exclude prompt, grader, latency and other overhead. SeqPass matches in expectation, not on every realized run. With U4 and Z4, actual mean comparator attempt and token budgets differ from target by at most 0.12\% across the 108 and 60 settings, respectively; SeqPass's own mean realized cost over 32 repeats differs by at most 2.22\%. Thus the exact risks are matched at expected cost, with small rounding or last-completion excess for the sampled comparators. Matching output tokens does not mean matching wall-clock time.

Independent random permutations use shared observed prefixes across applicable estimators and fresh policy coins; count-only pools use exchangeable hypergeometric labels. Comparator risk is the mean of squared curve errors over replays, not the mean of per-replay RMSEs. We use the finite-pool risk directly because a common i.i.d.\ reference correction is not justified for biased model-based estimators. Appendix~\ref{app:oldexp} describes the reference-variance adjustment used in the original exact replay. The median within-setting Monte Carlo standard error of comparator RMSE, by the delta method, is roughly 4--9\% of RMSE for the primary methods. Small differences should not be interpreted as resolved wins.
 
\paragraph{Implementation verification.}
We rerun the original verification program and the outward-rounded integer certificates for $K=128,256,512$. The new analytic U4/Z4 risks agree with all archived B4 results to better than $10^{-9}$ squared percentage points, and expected costs agree to relative tolerance $10^{-10}$. The new endpoint expectation identities are checked across all finite-pool success counts in the replay, independently of the Monte Carlo estimates. The companion archive retains the official pinned-source hashes, frozen weights, per-replicate errors and costs, per-$k$ curves for the panel, exact calculations for Appendix~\ref{app:oracle_new} and scripts. It reports 50,544 method--policy--setting replay records for the primary and multi-budget experiments, excluding the uncapped sensitivity; the same trajectories are reused across multiple records.

\subsection{Extended Limitations}\label{app:full_limits}
The deepest distinction is between a question on which no sample can ever succeed and one on which success is possible but rare. At $p=0$ an earlier deadline reduces cost without introducing sampling noise. At small positive $p$ the same decision raises the variance floor in Theorem~\ref{thm:rare}. A pool of failures alone cannot resolve this distinction. For instance, at $p=1/N$ a depth-$N$ pool is all failures with probability approaching $e^{-1}$. This limits what the association in Figure~\ref{fig:emp} can establish.

The experiments hold the grader and generator fixed. Feedback between attempts, changes in decoding, correlated samples and grading errors can all undermine the interpretation as an i.i.d.\ model curve. Random permutation still gives a well-defined finite-pool estimand. We retain publisher labels and have not independently regraded the solutions. Matching expected counts or output lengths does not account for parallel latency or the cost of checking each completion. A system that cannot grade online may be unable to implement these policies economically.

Other choices include signed estimators, rules using independent difficulty features, and cross-question shrinkage that trades bias for precision. Earlier capped mixture fits sometimes outperformed our fixed-count rules (Appendix~\ref{app:history}). Error at one selected budget, simultaneous confidence bands and model rankings also require different objectives. The reported medians describe the observed configurations. Substantial overlap and prior access to historical outcomes preclude interpreting the win counts as independent replications.

\section{Additional Results}\label{app:extraresults}
\subsection{Distribution of Matched-Cost Gains}
\begin{figure}[ht]
\centering\includegraphics[width=\linewidth]{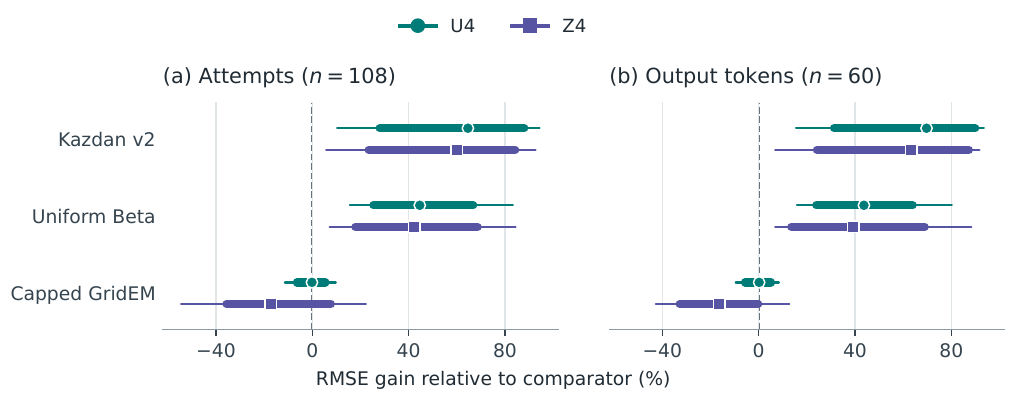}
\caption{Distribution of matched-cost RMSE gains across settings. The marker is the median, the thick segment the interquartile range, and the thin segment the 10th--90th percentile range (not a confidence interval). Positive values favor SeqPass; tails beyond these quantiles are not drawn. Each panel uses all available settings, with no outcome-based filtering.}\label{fig:gain}
\end{figure}

Figure~\ref{fig:gain} complements Table~\ref{tab:practical} with the spread across settings, including overlap around zero against GridEM. The 90\% intervals in Section~\ref{sec:results} are Student-$t$ intervals for the sampled mean squared error. They are conditional Monte Carlo diagnostics, not statistical tests over independent benchmarks.
 
\subsection{Uncapped Sampling and Multi-Budget Comparisons}
The scaling result against Kazdan remains strong for $K=256$ and 512 (Table~\ref{tab:scaling}). GridEM is slightly more favorable to U4 at $K=512$, with a median 4.07\% reduction and 16/25 wins, but this is not a stable advantage across depths or costs. The capped rule is an equal-information comparison. In a separate sensitivity run on the five $K=512$ multi-budget pools, the original dynamic prioritization may use up to $N$ attempts per problem, with the same total cost and 24 replays. Its median attempt RMSE reductions against the uncapped version are $+58.40\%$ for U4 and $+67.45\%$ for Z4 (both 5/5). On the two pools with token lengths the medians are $+45.58\%$ and $+21.38\%$ (both 2/2). The uncapped policy can concentrate an extremely large number of draws on failure-only questions (up to 10,000 in the observed Z4 sensitivity). We do not infer results for all pools from this smaller test.

\begin{figure}[t]
\centering\includegraphics[width=\linewidth]{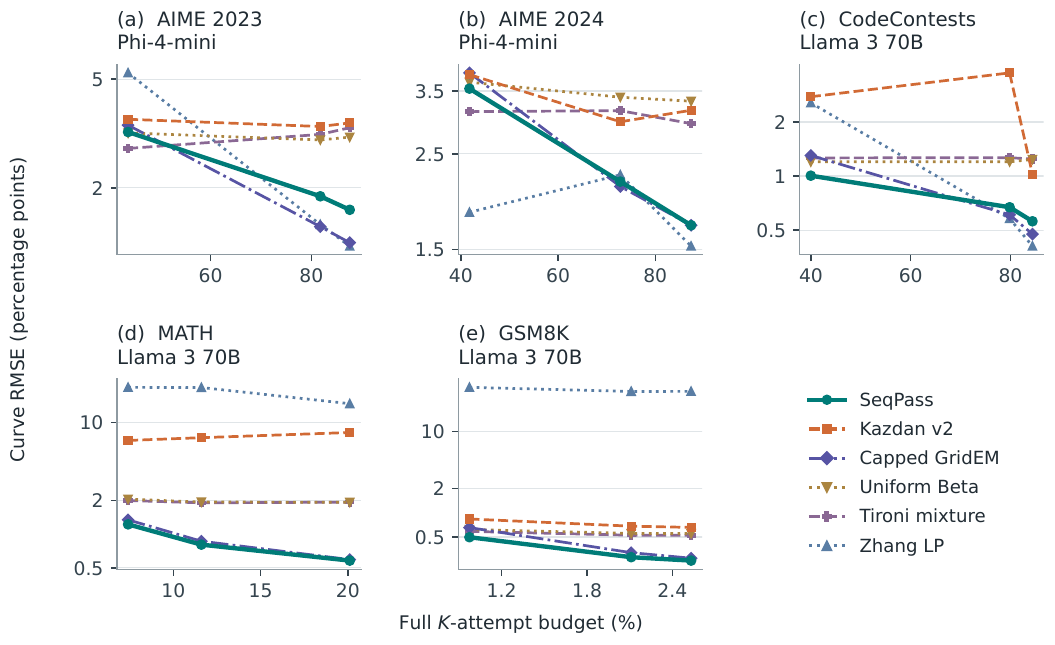}
\caption{Error--cost curves at $K=512$ for the five multi-budget pools, using U2, U4 and U8. Horizontal position is the expected proportion of a full $K$-attempt evaluation, shared by practical methods at each point up to rounding. Each curve's points correspond to separately frozen policies, not to checkpoints from a single run.}\label{fig:frontier}
\end{figure}

\paragraph{Multi-budget evaluation.}
We additionally select a metadata-only panel comprising AIME 2023 and 2024 (lexicographically first model, Phi-4-mini), and CodeContests, GSM8K and MATH using Llama 3 70B Instruct. All five pools support $K=128,256,512$ (15 settings), with output lengths in six settings. For each depth we evaluate U2, U4, U8 and Z4 using the replay protocol above. For the more expensive Tironi and Zhang reimplementations we use the first 12 attempt-matched permutations per setting (not token-matched). All 15 settings and all four policies are included without outcome-based filtering. Figure~\ref{fig:frontier} shows the absolute RMSE frontier at $K=512$, including the strongest fitted comparators.

\begin{figure}[ht]
\centering\includegraphics[width=.76\linewidth]{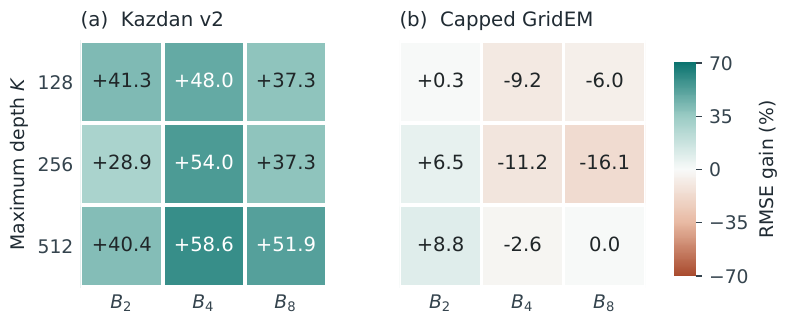}
\caption{Median reduction in finite-pool curve RMSE (\%) across the five panel pools at matched expected attempt cost. Columns give the budgets for U2, U4 and U8. Positive values favor SeqPass.}\label{fig:heatmap}
\end{figure}

\begin{table}[ht]
\centering\smalltab
\caption{Multi-budget panel (15 settings per policy, attempts). Median gain (\%, wins). Tironi, Adaptive Mix. and Zhang LP use 12 replicates each. Kazdan, Uniform Beta and GridEM use 32 each.}\label{tab:panel}
\setlength{\tabcolsep}{4.1pt}
\begin{tabular}{lrrrrrr}\toprule
Policy & Kazdan & Uniform Beta & Tironi & Adaptive Mix. & Zhang LP & GridEM\\\midrule
U2 &$+33.94$ (15)&$+19.74$ (12)&$+15.22$ (11)&$+16.06$ (12)&$+39.24$ (11)&$+8.08$ (11)\\
U4 &$+54.02$ (15)&$+41.09$ (15)&$+45.15$ (15)&$+33.98$ (14)&$+3.56$ (8)&$-9.22$ (4)\\
U8 &$+45.93$ (15)&$+50.09$ (15)&$+51.03$ (15)&$+43.29$ (15)&$+5.03$ (8)&$-5.96$ (6)\\
Z4 &$+62.75$ (15)&$+39.97$ (15)&$+43.97$ (15)&$+26.46$ (14)&$+6.80$ (10)&$-4.35$ (6)\\\bottomrule
\end{tabular}
\end{table}
The lower-budget U2 variant is competitive with GridEM in the selected panel (median $+8.08\%$, 11/15 wins) but does not dominate for U4 or U8. Against the partial Tironi and Zhang implementations, all medians are positive, with less consistent gains against the polynomial estimator. The small panel and 12-replay uncertainty prevent a claim of stable superiority to either full published algorithm. Figure~\ref{fig:heatmap} compares the budget and horizon regimes. We emphasize the frozen U variants individually rather than selecting the best after seeing test results.

\section{Exact Replay and Conditioning}\label{app:oldexp}
We use released outcomes to integrate over random orders of actual generations. This lets us evaluate rare branches without the extra noise of Monte Carlo replays. In particular, a question with one recorded hit remains in the calculation even if nearly all permutations would be abandoned early.

\paragraph{Pools and chronology.}
The original exact replay uses 49 model--dataset--configuration pools with 27,419 question records and 13,222,464 recorded attempts, including attempts represented by sufficient counts. There are 81 pool--depth combinations. We use the largest power of two at most $\min(N/2,512)$ for pools of depth $N<1024$ and all of $128,256,512$ otherwise. Output lengths support 60 of the 81 comparisons. A separate extension applies the identical frozen policies to nine earlier count-only pools omitted from that replay, comprising 1,210 records with 10,000 attempts each. The original comparison reports the 27 additional comparisons separately. The combined 58 pools represent 25,322,464 attempts. Shared questions, subsamples, model variants and repeated evaluations at different $K$ make these dependent observations. Appendix~\ref{app:data} gives the inventory.

\paragraph{Frozen policies.}
We use two implementations of \eqref{eq:convex}. The uniform policy (U) uses $\mu=\mathrm{Beta}(1,1)$. The zero-mass policy (Z) uses $\mu=\tfrac12\delta_0+\tfrac12\mathrm{Beta}(1,1)$. Both use the cost of $r=4$ under their respective working distribution. Their real costs can differ. We therefore compare each separately with baselines at its own expected cost. Earlier failures on MiniF2F motivated Z. We froze the design before the joint replay but had already seen results on these pools. This is a retrospective study.

The candidate schedules are fixed counts $1,2,4,8,16,K$, mandatory prefixes of lengths $4,8,\ldots,K/2$ followed by first success, and two previously selected switching schedules per depth. Deadlines range over $\D$. We use SLSQP with an analytic gradient on the simplex. Numerical details and the schedules are in Appendix~\ref{app:policy}. Under U the total mass on $d<K$ was below $1.1\times10^{-8}$ at every depth. Under Z the median probability of actually stopping early on zero successes was 17.28\% across the original 81 configurations.

\paragraph{Exact finite-pool targets.}
For question $i$ with $s_i$ hits in $N$ recorded attempts, put
$F_{i,k}=\bin{N-s_i}k/\bin Nk$. Every replay targets $1-F_{i,k}$ under sampling without replacement. We evaluate $A_{tc}$ by averaging hypergeometric probabilities over questions. With recorded token lengths, let $\bar l_{i1},\bar l_{i0}$ be the within-question means for correct and incorrect completions. Conditional on any observed endpoint, expected output length is $c\bar l_{i1}+(t-c)\bar l_{i0}$. A missing class has coefficient zero. The budgets exclude prompts, grading, parallelism and latency.

\paragraph{Risk scale.}
We first compute $R_{\rm pool}=10^4 V/m$ in squared percentage points, using the conditional finite-pool variances. Following the original analysis, we report $\mathrm{RMSE}=\sqrt{R_{\rm pool}+\Delta}$ with
\begin{equation}\label{eq:adjust}
 \Delta=\frac{10^4}{m^2 L}\sum_{i=1}^{m}\sum_{k\in\D}\big(F_{i,k}^2-F_{i,2k}\big),
\end{equation}
where the outer index $i$ runs over questions. For an i.i.d.\ pool, $\E F_{i,2k}=q_i^{2k}$, so the difference estimates the variance of the full-pool failure statistic. Total variance justifies the adjustment for fixed designs when $N\ge2K$. It gives no unbiasedness guarantee for square roots, ratios or a policy selected on the evaluation pool. For these unbiased component rules, the same nonnegative $\Delta$ applies to all methods in a comparison and cannot change the winner. It is not used for the model-based comparisons in the main text. We also report unadjusted results.

We define gain as $100(1-\mathrm{RMSE}_{\rm policy}/\mathrm{RMSE}_{\rm comparator})$. Positive values favor the policy. Medians give each pool--depth configuration equal weight.

The median costs of U are 49.18\% of drawing all $K$ attempts and 59.94\% of generating all output tokens. These fractions describe resource use at different risks and do not establish equal-precision savings.

\paragraph{Conditioning helps on the same trajectories.}
For Z the median RMSE reduction of \eqref{eq:rb} relative to raw first-hit IPW is 55.56\% across 81 settings and 49.98\% on the 60 with lengths. For U it is 52.53\% and 48.82\%. Raw IPW ignores draws collected after the first hit. These are estimator ablations at identical sampling cost. Conditioning the schedule-specific endpoint estimates again to remove the schedule mark has much smaller effects. Under U the median gain is 0.037\% for attempts and 0.031\% on the token subset. Under Z both medians are below 0.001\%.

\section{Distribution-dependent approximation bounds}\label{app:mom}
The optimization of scalar unbiased binomial plans predates the curve problem \cite{wasan}. Here we exploit the shared sequence for multiple powers of $q$. Define $m_s=\E_\mu q^s$ and
\[
 J_0(p)=\sum_{k\in\D,\,k<K} k^2 p q^{2k-1},\qquad
 L_{\rm info}=\frac{m_K-m_{2K}+(\E_\mu\sqrt{J_0})^2/B}{L}.
\]
For $K>1$ and $C_0<K$, put $\rho=(B-C_0)/(K-C_0)$. The full-depth risk is
\[
 V_F=\frac1L\sum_{k\in\D}
 \left(\sum_{u=0}^k \frac{\bin ku\bin{K-k}{k-u}}{\bin Kk}m_{2k-u}-m_{2k}\right).
\]
To see this, draw two independent uniform $k$-subsets of the same $K$ positions. Given the bits, the probability that both fail equals the square of the full-sample subset failure estimator. Given overlap $u$, the union of the two subsets fails with probability $q^{2k-u}$. The weight in the sum is the overlap probability.

For the dyadic grid, $V_0=(m_1-m_{2K})/L$ by telescoping. A mixture of first hit and full sampling is a feasible mixture of degenerate two-level policies, giving the following analytic bound for every $C_0\le B\le K$:
\begin{equation}
 0\le V_2(B)-V_*(B)\le (1-\rho)V_0+\rho V_F-\max(V_F,L_{\rm info}).
\end{equation}
Indeed, condition any unbiased rule on the total of the latent $K$ bits. This conditional mean is independent of $p$ as a function of the total. By completeness of the binomial family it must be $H_k(S_K)$ in \eqref{eq:ratio}. Completeness follows by dividing a zero polynomial combination of binomial probabilities by $q^K$ and comparing coefficients in $p/q$. Hence $V_F$ is a lower bound.

For $0<p<1$, the stopped likelihood has score $(S_T-pT)/(pq)$. Its variance is $\E_p T/(pq)$ because the step increments have mean zero given the past and each draw indicator is predictable. Differentiating the finite sum for $\E_pY_k$ gives covariance $kq^{k-1}$ with this score. Cauchy--Schwarz yields $\Var_pY_k\ge k^2pq^{2k-1}/\E_p T$. Sum over $k<K$ and use $\E_\mu[J_0/\E_p T]\ge(\E_\mu\sqrt{J_0})^2/B$. With no failure deadline the terminal coordinate is exactly the hit indicator, contributing $m_K-m_{2K}$. This proves the second lower bound. Endpoints $p=0,1$ contribute zero. If $C_0=K$ or $K=1$ the two design classes have equal optimal risk.

For beta distributions $m_s=\mathrm B(\alpha,\beta+s)/\mathrm B(\alpha,\beta)$. Jensen's inequality for the norm gives a fully beta-function lower bound on $(\E_\mu\sqrt{J_0})^2$ by summing $k^2[\mathrm B(\alpha+1/2,\beta+k-1/2)/\mathrm B(\alpha,\beta)]^2$ over $k<K$. Given a particular witness $U$, let $E_\lambda$ be the right side of \eqref{eq:bound}. If $L_0=\max(V_F,L_{\rm info},U-E_\lambda)>0$, then $V_2/V_*-1\le U/L_0-1$. The information argument assumes i.i.d.\ draws. For permutation replay we retain only the full-sample and state-based bounds.

\begin{table}[ht]
\centering\smalltab
\caption{Floating-point checks at $K=128$ for the uniform $B_4$ two-level witness. All three entries are percent variance excess relative to the optimal monotone rule at the witness's own cost. The bound uses the state inequality and full-depth floor. The last column reoptimizes the two-level rule for each law.}\label{tab:bounds}
\begin{tabular}{lrrr}\toprule
Distribution&Bound&Actual witness&Best two levels\\\midrule
$\mathrm{Beta}(1,1)$&2.8942&2.8936&2.8936\\
$\mathrm{Beta}(0.5,0.5)$&2.5449&2.5447&2.1261\\
$\mathrm{Beta}(1,5)$&3.5965&3.5962&3.2235\\
$\mathrm{Beta}(1,0.1)$&5.8572&4.6072&0.0557\\
Eleven pools, plug-in median&2.927&2.690&1.845\\
Eleven pools, permutation median&4.142&3.403&2.331\\\bottomrule
\end{tabular}
\end{table}
Table~\ref{tab:bounds} uses $\lambda=0.0005762919880192954$ and the nonnegative part of the gain-versus-cost secant slope between the witness schedules, keeping the tighter bound. Plug-in rows set $p_i=s_i/N$. Neither the plug-in nor the permutation rows give confidence bounds on unknown model probabilities.

\section{Integer verification of the finite guarantees}\label{app:cert}
\begin{table}[ht]
\centering\smalltab
\caption{Computer-assisted bounds under the uniform design distribution. The first three percentages upper-bound relative \emph{variance} excess over the monotone optimum. The last two lower-bound \emph{RMSE} reduction against the convex hull of fixed counts. $B_r$ is the expected cost of threshold $r$. Bounds are rounded outwards.}\label{tab:cert}
\begin{tabular}{rrrrrrr}\toprule
$K$ & Intervals & All budgets & $B\ge K/4$ & $B\ge K/2$ & $[B_2,B_4]$ & $[B_2,B_8]$\\\midrule
128&270&7.372\%&0.893\%&0.070\%&5.54\%&2.81\%\\
256&360&8.956\%&0.766\%&0.063\%&8.96\%&5.59\%\\
512&447&9.633\%&0.727\%&0.053\%&11.97\%&8.77\%\\\bottomrule
\end{tabular}
\end{table}
\paragraph{A finite guarantee and its limit.}
Under $\mu=\mathrm{Beta}(1,1)$, $A_{tc}=1/(t+1)$ and $B_r=\sum_{t=0}^{K-1}\min(t+1,r)/(t+1)$. Table~\ref{tab:cert} certifies $V_2(B)\le1.10 V_*(B)$ over every $B\in[C_0,K]$ at three specified depths. At $K=512$, $\mu=\mathrm{Beta}(1,5)$ and $B=B_2$, however, we obtain $V_2(B)\ge0.019204489$ and $V_*(B)\le0.017245610$. Thus the excess exceeds 11.35\% even when both designs know this prior. Appendix~\ref{app:cert} gives the integer verification procedure. These comparisons concern the best lottery for each budget. A single frozen lottery need not attain these bounds after a change of distribution.

Subtract $C_0$ from each cost. Set $Q=10^{12}$, $P=10^{14}$ and $S=QP$. For every positive state form $g_{tc}=\lfloor SG_{tc}\rfloor$, $a_t^-=\lfloor Q/(t+1)\rfloor$, $a_t^+=\lceil Q/(t+1)\rceil$, and $v=\lfloor SV_0\rfloor$. All needed quantities under the uniform law are rational. Each certificate endpoint stores a two-level schedule, an upper cost $x=\sum a_t^+$ and an upper risk $y=v+1-\sum g_{tc}$, summed over its continuation states. The point $(x/Q,y/S)$ is conservative in both coordinates.

At each segment's integer price $\ell\ge0$, the verifier independently computes
\[
 I_\ell=v-\max_h\sum_{(t,c):c<h_t}(g_{tc}+1-\ell a_t^-).
\]
The maximum uses the monotone recursion of Appendix~\ref{app:stateopt}. For additional budget $u/Q$, $S V_*(C_0+u/Q)\ge I_\ell-\ell u$. Between successive endpoints, the mixture upper risk is affine in $u$ and the lower line is positive. Their ratio is monotone or constant on that segment. Endpoint comparisons suffice. The verifier checks endpoint feasibility, adjacency, slope values, strict denominator positivity, interval coverage from zero to at least $Q(K-C_0)$ and the claimed bounds, including segments intersecting a budget cutoff. The final upper point can lie slightly beyond the maximum real budget because of rounding. The interpolation at the real budget is still feasible.

For the fixed-count comparison, round each fixed count's cost and risk downward, take their lower convex hull, and compare with the same two-level upper curve at all breakpoints of either curve and at the endpoints of each claimed range. Checking squared ratios with rational arithmetic avoids square-root ambiguity. There are 270, 360 and 447 segments. The largest verified variance excess bounds are respectively 7.371361\%, 8.955471\% and 9.632094\%, rounded up.

\paragraph{Counterexample.}
For $\mathrm{Beta}(1,5)$, $A_{tc}=\bin{t-c+4}4/\bin{t+5}5$ and $m_s=5/(5+s)$. At $K=512$ and $B=B_2=42.44833745308\ldots$, take thresholds $8,7,6,5,4,3,2,1$ starting at times $1,8,10,13,17,23,40,98$. The cost is $42.40244283432\ldots$. At price $\lambda=58859/10^8$ the largest two-level net gain is at most $0.005261066993$. To verify this, let $P_t(i)$ be the cumulative net gain through time $t$ with threshold $i$, excluding zero states. Maximize
\[
 \max_{0\le t<K,\,1\le j\le K}
 \left[\max_{i\ge j}P_t(i)+P_{K-1}(j)-P_t(j)\right]
\]
using suffix maxima. Upper-round each gain at scale $10^{28}$ and lower-round each cost at $10^{20}$. For the feasible monotone witness lower-round its gains. Subtracting the net gain upper bound and $\lambda(B-C_0)$ from $V_0$ gives $V_2\ge0.019204489$. The feasible path gives $V_*\le0.017245610$. The comparison includes mixtures, since their net gain cannot exceed the largest component score. The finite counterexample uses integer computation. Theorem~\ref{thm:gap} itself uses no search.

\section{Frozen design specification}\label{app:policy}
For each depth use the candidate bank in Appendix~\ref{app:protocol}, including the two schedules for the main U and Z designs in Table~\ref{tab:policies}. The prefixes stop at the first positive count at or after $b$. In addition to $w\ge0$ and $\sum w=1$, require $\alpha_h\ge10^{-8}$ for numerical stability. When the final pre-cap threshold is one, require $\Prob(D=K\mid h)\ge1/32$. Otherwise require $\E[D\mid h]/K\ge1/32$. In the latter case a singleton at $K$ has a uniform first-hit location. All other positive endpoints have a first hit stochastically no later, by sampling a nonempty subset of at most $K$ positions or reserving a final hit. Both constraints therefore imply the desired endpoint cap. They are sufficient and can exclude better designs.

\begin{table}[ht]
\centering\smalltab
\caption{Schedule pairs and prior attempt budgets. An asterisk denotes the separate low-budget experiment. The main U and Z policies optimize over the entire bank including the pair. The Z budget is $(K+B_4)/2$.}\label{tab:policies}
\begin{tabular}{rrllrr}\toprule
$K$&$r$&First schedule&Second schedule&$B_r$ uniform&Z budget\\\midrule
64&4&$(16,5,2)$&$(16,6,2)$&14.6422&39.3211\\
128&$2^*$&$(13,3,1)$&$(19,3,1)$&9.8663&--\\
128&$3^*$&$(20,4,2)$&$(21,4,2)$&13.7994&--\\
128&4&$(33,5,2)$&$(29,6,2)$&17.3993&72.6996\\
256&4&$(35,6,2)$&$(36,6,2)$&20.1640&138.0820\\
512&4&$(46,6,2)$&$(40,7,2)$&22.9327&267.4664\\\bottomrule
\end{tabular}
\end{table}

For reproducibility, the dominant Z components at $K=128,256$ are $r=16$ with deadlines $K/2$ or $K$, using the shorter deadline with probabilities approximately 0.484 and 0.308. At 512, the main components are $r=16$ with deadline 256 (0.312) and a 256-prefix first-hit schedule with deadlines 256 (0.373) or 512 (0.315). Exact weights are used for ratios. We check a convex first-order gap by minimizing the tangent over the linear constraints. Frozen U gaps are below $4\times10^{-9}$ in per-question risk units. The largest Z gap is $9.56\times10^{-5}$ rounded up. We report the feasible designs, without assuming exact solver convergence. The separately fitted pool-specific diagnostic has a largest numerical gap of 0.066 squared percentage points, rounded up.

\section{Data sources and implementation audit}\label{app:data}
We use the following Hugging Face dataset owners and public repositories. Pool identifiers in the accompanying tables refer to a fixed model and prompt condition. We count question records once per pool, including shared problems. We do not deduplicate repeated answers within a run, since this would change the success law.

\paragraph{Reasoning and code.}
\href{https://huggingface.co/drproduck/datasets}{drproduck} provides 128 attempts on AIME 2025, HMMT February 2025, GPQA Diamond and LiveCodeBench (30, 30, 198 and 175 questions). Each has Qwen3 8B and 14B, and DeepSeek-R1-Distill-Qwen 7B and 14B. \href{https://huggingface.co/anirudhb11/datasets}{anirudhb11} provides 256 attempts on HMMT 2025 and LiveCodeBench v6 (30 and 131) for Qwen3.5-4B, GPT-OSS-20B and Gemma-4-E4B-it. Different LiveCodeBench subsets are kept separate.

\paragraph{Deeper math pools.}
For \href{https://huggingface.co/ENSEONG/datasets}{ENSEONG}, let P, Q and T abbreviate Phi-4-mini-instruct, Qwen2.5-3B-Instruct and Qwen3-4B-Instruct-2507. Each has 30 questions per year on AIME 2023, 2024 and 2026, with six 256-sample shards at temperature 0.7. The AIME 2023 T pool has five usable shards because seed 128 duplicates seed 64. Two 500-question \href{https://huggingface.co/HanningZhang/datasets}{HanningZhang} MATH test pools use Llama 3 and 3.1 at temperatures 1 and 0.7, respectively, with 1,024 samples each.

\paragraph{Low-budget and replication series.}
P00--P10 are separate ENSEONG pools with 256 samples per question. P00 is MATH-500 (P), P01--03 are AIME 2025 (P, Q, T), P04--06 are GSM8K and P07--09 are MATH (each in the order Llama-3.2-3B-Instruct, P, Q). P10 is a 500-question MATH subset (T). These 20,047 records contain 6,349 distinct question hashes. R0--R2 are \href{https://huggingface.co/mnoukhov/datasets}{mnoukhov}'s GSM8K-Platinum pools with 1,209 questions and 1,024 samples each, using Qwen2.5-0.5B Instruct, its user-prompt variant and the base model.

\paragraph{Ten thousand attempts.}
We use the released samples of Brown et al.\ \cite{brown} and code results distributed by Kazdan et al.\ \cite{kazdan}. R70 and R8 denote 130 common MiniF2F-MATH items from \href{https://huggingface.co/datasets/ScalingIntelligence/monkey_business}{ScalingIntelligence/monkey\_business}. The extension uses GSM8K (127) and MATH (128) for the same two model sizes, and five 140-question \href{https://github.com/jlkazdan/monkeys_revisited}{CodeContests} pools. We sum binary labels by item and model. A shallow 16-attempt Qwen pool in the early inventory cannot support the stated depths. The archive retains identifiers, counts or arrays, revision information where available, and input checksums.

\subsection{Which parts have appeared in code?}\label{app:code}
In the earlier audit we rechecked 27 entries in two source manifests (22 distinct file URLs). The fetched files matched the archived SHA-256 digests. For the new comparison we verified the local pinned Kazdan fitting and runner source hashes again and compared Algorithm 1 and the adaptive-likelihood discussion to the November 24, 2026 v2 PDF. The source commit is pinned for reproducibility; we do not assert that it equals the current repository HEAD. These are targeted implementation checks. They cannot rule out an equivalent method in another source or version.

\begin{itemize}
\item \href{https://github.com/openai/human-eval/blob/b9453e8f1865df0a0057a1383767caa400acfbcf/human_eval/evaluation.py#L13-L36}{HumanEval}
and \href{https://github.com/LiveCodeBench/LiveCodeBench/blob/28fef95ea8c9f7a547c8329f2cd3d32b92c1fa24/lcb_runner/evaluation/pass_k_utils.py}{LiveCodeBench} compute the fixed-count combination ratio. EvalPlus, BigCode and Hugging Face Evaluate also implement fixed-sample scoring. The \href{https://github.com/conorfhayes/beyond-the-best-guess/blob/09793dd25a0b4048af8cd02c00292c1e413d7830/es_pass_k/eval_pass_k.py#L58-L75}{fixed-$n$ helper in beyond-the-best-guess} caps the requested order at the available size. Our endpoint law instead accounts for the event that sampling ended at that size.
\item The \href{https://github.com/jlkazdan/monkeys_revisited/blob/5c4edffeabe29c745d0e29c0af5b85606686212a/experiments/src/runners/simulate_pass_at_k_estimation.py#L125-L161}{Kazdan et al.\ simulation} prioritizes fewer successes, breaking ties by fewer attempts and randomized order. Its \href{https://github.com/jlkazdan/monkeys_revisited/blob/5c4edffeabe29c745d0e29c0af5b85606686212a/monkeys/analyze.py#L3215-L3258}{analysis code} fits a likelihood model. This reallocates draws across problems. Our design uses within-problem observations and requires unbiasedness for each problem.
\item The \href{https://github.com/cran/clinfun/blob/b6d6b5b8ac0d42b5e6541b9576b2750b1ea7b659/R/ph2simon.R#L90-L98}{clinfun two-stage estimator} implements conditional counting for a scalar success probability. The \href{https://github.com/ksauby/ACS/blob/master/R/pi_i.R#L24-L29}{ACS inclusion probability} $1-\bin{N-m}n/\bin Nn$ and \href{https://github.com/ksauby/ACS/blob/master/R/y_HT.R#L78-L87}{network estimator} use the same hit-probability algebra as our full-depth count correction. The additional steps here handle forced terminal successes and share endpoint weights across the entire curve.
\end{itemize}

\paragraph{AI use.}
We used Codex for code, analysis, figures, literature search and drafting text. The authors verified all results and take responsibility.

\section{Earlier experiments and additional results}\label{app:history}
Several preliminary experiments influenced the designs. This section records their protocols and outcomes separately because the objectives, pool depths and comparators changed. The first two stages below summarize archived runs. We recomputed the low-budget results and the main policy comparisons from the stored inputs.

\paragraph{Fixed success counts.}
We originally minimized the product of mean attempts and mean curve variance under a uniform design distribution over $p$, giving $r=7,10,15,25$ for $K=64,128,256,512$. This product is a heuristic for repeated runs. Each choice has its own matched budget. At $K=64$, 400 permutations per pool across the initial 22 reasoning and code pools gave the following median percentage reductions in finite-pool RMSE. We evaluated the last row by endpoint probabilities. Appendix~\ref{app:earlydiag} gives the optimized batching reference.
\begin{center}
\smalltab
\begin{tabular}{lrr}\toprule
Attempt-matched comparator & $r=4$ & $r=7$\\\midrule
Dynamic allocation, original fitting functions \cite{kazdan} &81.42&87.19\\
Dynamic allocation, stabilized two-start fit &51.57&57.84\\
Dynamic allocation, item posterior prediction&43.35&48.98\\
Dynamic allocation, 65-point grid mixture&49.55&53.76\\
Uniform allocation, plug-in beyond observed depth&43.83&45.37\\
Fixed-size formula at a random endpoint&30.97&16.91\\\bottomrule
\end{tabular}
\end{center}
At the last coordinate alone the two rules won just 19 and 17 of 22 comparisons against the original fit. A threshold transferred from other models on the same benchmark tied the uniform choice at the median, with nine wins, four ties and nine losses.

\paragraph{Why a strong model-based baseline matters.}
The next stage used 100 permutations in each of 55 settings (31 at 128, 15 at 256 and nine at 512). Dynamic allocation can spend heavily on unsolved questions. We examined caps from $K/4$ to $4K$ where feasible. Imposing the same per-item maximum $K$ and estimating a mixing law by 100 expectation--maximization iterations on a 129-point probability grid changed the conclusion. This fit maximizes a mixture of prefix likelihoods $p^c(1-p)^{t-c}$ numerically and predicts the curve by integration. It need not be unbiased. We implemented this variant in addition to the original functions.

In a follow-up using 400 fresh randomizations of the six 256-attempt pools, output-token matching gave the following results. Parentheses show wins out of six. The empirical i.i.d.\ analysis resamples with replacement at $\hat p_i=s_i/N$.
\begin{center}
\smalltab
\begin{tabular}{rllr}\toprule
$K$ & Target & $r=4$ vs.\ capped grid & Prior choice vs.\ capped grid\\\midrule
128 & Finite pool & $-3.14\%$ (0) & $-1.76\%$ (1)\\
256 & Finite pool & $-5.85\%$ (0) & $-0.45\%$ (3)\\
128 & Empirical i.i.d. & $-3.05\%$ (1) & $-0.52\%$ (2)\\
256 & Empirical i.i.d. & $-4.49\%$ (0) & $-0.67\%$ (1)\\\bottomrule
\end{tabular}
\end{center}
For the nine older pools at $K=512$, 200 randomizations yielded $-3.19\%$ and $-2.30\%$ on attempts (both 2/9). The stage-two budget checks recorded up to 0.144\% extra attempts and 0.089\% extra output tokens on average from rounding or finishing a completion. When $K=N$ the last finite-pool target is deterministic given the pool, making these results particularly sensitive to the estimand. These depths are excluded from the original 49-pool analysis in Appendix~\ref{app:oldexp}.

\section{When do additional successes beat repeated first hits?}
Write $C_r,V_r$ for cost and integrated variance under a fixed count $r$, and put $J_r=C_rV_r$. If a budget buys $n$ independent complete benchmark runs, averaging their curves divides variance by $n$. Thus $J_r$ measures error times total expected cost when the number of runs can be matched exactly, or asymptotically as the budget grows. This is distinct from interpolating two policies on a single question.

\begin{proposition}
For i.i.d.\ trials on each question, let $m_k=\min(r,\lfloor K/k\rfloor)$ and $\pi_k$ be the share of first-hit risk due to $k$, proportional to $\int q^k(1-q^k)\,d\mu$. If $V_1>0$, then
\[
 \frac{J_r}{J_1}\le\frac{C_r}{C_1}\sum_{k\in\D}\frac{\pi_k}{m_k}.
\]
\end{proposition}
\begin{proof}
Read the stream as $m_k$ consecutive experiments, each ending at its first hit or after $k$ attempts. They occupy at most $K$ draws and at most $r$ successes. The $r$th hit cannot precede the last experiment's end. By independence of fresh draws, their hit indicators are independent with common mean $f_k(p)$. Their average is available from the stopped path and has variance $q^k(1-q^k)/m_k$. Proposition~\ref{p:end} bounds the endpoint variance by this value. Integrate and sum over the grid.
\end{proof}

For $K=64$ and $r=4$ on the dyadic grid a sufficient condition is $(C_4/C_1)(1+\pi_{32}+3\pi_{64})<4$. A heterogeneous counterexample has 99 questions at $p=0.999$ and one at $p=0.001$. Exact substitution yields $J_4/J_1=1.351847\ldots$.

\paragraph{Homogeneous case.}
At $K=64$ with a common $0<p<1$, both the dyadic and dense grids give $J_r<J_1$ for every $2\le r\le64$. This finite claim has a short computer-assisted certificate. Index the endpoints by failures $f=0,\ldots,K$, with $t=\min(K,f+r)$, $c=t-f$, $n=t-\ind\{c=r\}$ and $P_f=\bin nf p^c q^f$. Let $a_{fk}=1-U_{t,c,k}$. Form
\[
 A_r=\sum_f t P_f(p+q)^{K-t},\quad
 B'_r=\sum_f P_f(p+q)^{2K-t}\sum_{k\in\D}a_{fk}^2
        -\sum_{k\in\D}q^{2k}(p+q)^{2K-2k}.
\]
At $p+q=1$ their product equals $LJ_r$. Expanding $A_1B'_1-A_rB'_r$ by the binomial theorem in $p^j q^{192-j}$ gives zero coefficients at $j=0,191,192$ and strictly positive coefficients at $1\le j\le190$ in all 126 rational checks. This comparison concerns repeated serial first-hit runs.

\paragraph{Numerical cross-checks.}
For the failure-deadline estimator we enumerated binary paths at $K=2,\ldots,8$ under fixed and mixed plans. All 14,280 exact rational checks by total count and integer $k$ passed. A separate forward recursion propagating surviving path fractions reproduced the frozen numerator and denominator weights to within $4.5\times10^{-13}$ on the design grids. The maximum absolute mean error on observed count strata in the 58-pool replay was below $5\times10^{-11}$.
\clearpage
\section{Oracle Diagnostics}\label{app:oracle_new}
The oracles match each policy's expected attempts or tokens but use the full evaluation pool to choose a design, mixture weights and pilot controls. The methods in Section~\ref{sec:results} lack this information. Unbiasedness holds for fixed designs. The optimized envelopes are retrospective diagnostics.

\subsection{Finite-pool comparisons}
The fixed-count frontier mixes thresholds $r=1,\ldots,K$. The restricted oracle adds mandatory prefixes, one-unit threshold drops, optimized first-hit checkpoints and randomized continuation after a failed pilot. The expanded oracle also permits all nonincreasing positive thresholds and arbitrary first-hit survival schedules. Both use a lower convex envelope with independent draws per question and retain the selected rule's identity (Appendix~\ref{app:oracle}). Table~\ref{tab:oracle_new} isolates first-hit batching.

\begin{table}[H]
\centering\smalltab
\caption{Exact finite-pool median gain (\%, wins/feasible settings) on all pools and the 15-setting panel. Fixed-count and first-hit rules can exceed the budget even at minimum cost. U8 ties the fixed-count frontier within numerical tolerance on the panel.}\label{tab:oracle_new}
\begin{tabular}{llrrr}\toprule
Scope & Policy & Fixed counts & First-hit batching & Expanded oracle\\\midrule
All, attempts & U4 & $+5.49$ (97/108)&$+18.03$ (108/108)&$-2.62$ (0/108)\\
All, attempts & Z4 & $-21.09$ (17/85)&$+8.23$ (63/85)&$-14.45$ (30/108)\\
All, tokens & U4 & $+5.82$ (59/60)&$+14.36$ (60/60)&$-2.32$ (0/60)\\
All, tokens & Z4 & $-12.03$ (18/54)&$+5.47$ (39/54)&$-13.16$ (12/60)\\\midrule
Panel, attempts & U2 & $+20.10$ (7/7)&$+16.62$ (7/7)&$+3.68$ (11/15)\\
Panel, attempts & U4 & $+5.63$ (13/15)&$+13.47$ (15/15)&$-2.12$ (0/15)\\
Panel, attempts & U8 & $0.00$ (ties)&$+15.12$ (15/15)&$-0.55$ (0/15)\\
Panel, attempts & Z4 & $-5.16$ (3/10)&$+12.93$ (8/10)&$-4.71$ (6/15)\\\bottomrule
\end{tabular}
\end{table}

\begin{figure}[H]
\centering\includegraphics[width=.86\linewidth]{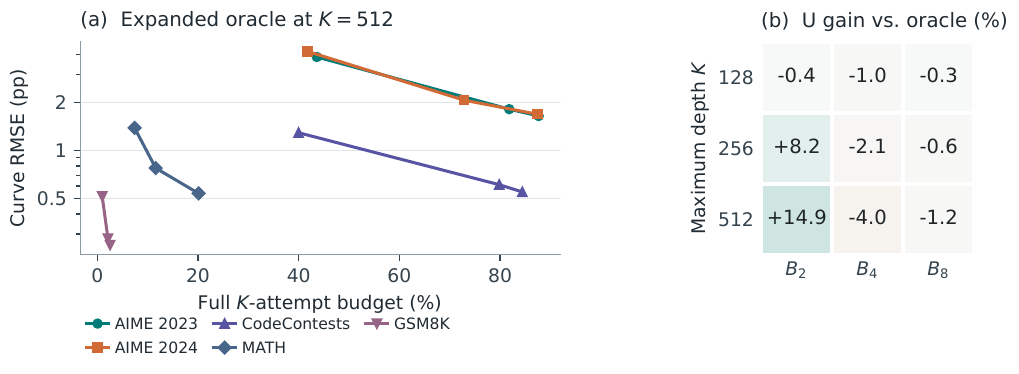}
\caption{Expanded oracle on the five pools in Figure~\ref{fig:frontier}. Left, RMSE at the attempt budgets of U2, U4 and U8. Right, median RMSE reduction (\%) of each policy relative to the oracle.}\label{fig:oracle_panel}
\end{figure}

Figure~\ref{fig:oracle_panel} shows the attempt budgets. U2's median token gain is $+7.38\%$ (4/6). No policy meets the original stability criterion against the expanded reference (80\% wins and 2\% median gain or more on both metrics, with positive gains across depths).

\subsection{Sensitivity to the common i.i.d. correction}
\begin{table}[H]
\centering\smalltab
\caption{Original 49 pools. Entries are median RMSE reductions in percent and wins over feasible comparisons. The last column removes the common correction in \eqref{eq:adjust} for the expanded oracle. Each row uses its policy's own expected cost.}\label{tab:main}
\begin{tabular}{llrrrrr}\toprule
 & & \multicolumn{2}{c}{Fixed-count frontier}&\multicolumn{2}{c}{Expanded oracle}& Pool only\\
Policy&Cost&Gain& Wins&Gain& Wins&Gain\\\midrule
U&Attempts&$+5.21$&72/81&$-2.08$&0/81&$-2.45$\\
U&Tokens&$+4.82$&59/60&$-1.81$&0/60&$-2.32$\\
Z&Attempts&$-14.83$&17/73&$-14.86$&15/81&$-18.78$\\
Z&Tokens&$-9.42$&18/54&$-11.53$&12/60&$-13.16$\\\bottomrule
\end{tabular}
\end{table}

The adjustment in \eqref{eq:adjust} changes the scale of the gains while preserving the ordering within each comparison. Table~\ref{tab:main} reports both scales for the original 49 pools. With negligible mass on early failure stops, U uses individual schedules already represented in the expanded family. Removing the schedule identity can still reduce variance, as quantified in Appendix~\ref{app:oldexp}.

\begin{figure}[H]
\centering\includegraphics[width=\linewidth]{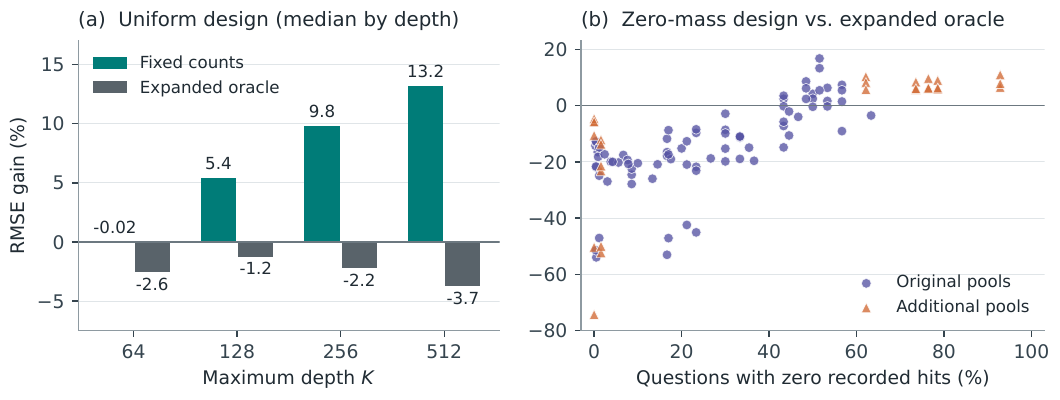}
\caption{Attempt-matched comparisons. Left, the same U estimates measured against two comparators on 49 pools. Right, Z against the expanded oracle on all 108 configurations. Points for several depths can share an observed zero fraction. The horizontal coordinate is a retrospective statistic and cannot identify an atom at $p=0$.}\label{fig:emp}
\end{figure}

Across the 108 attempt settings, adjusted median gains for U were $+4.93\%$ against fixed counts (97/108) and $-2.23\%$ against the expanded family (0/108). For Z the latter gain was $-11.96\%$ (30/108), including $+5.71\%$ (15/27) on the additional pools. On the original pools, conditioned IPW under Z gives median gains against the expanded reference of $-15.28\%$ and $-13.60\%$ for attempts and tokens, respectively.

\paragraph{Variation across pools.}
Table~\ref{tab:deep} separates the eleven deep pools by benchmark and model. Output lengths were unavailable for these pools. The association in Figure~\ref{fig:emp} is descriptive. In the original pools, splitting after inspection at 40\% observed zero questions gives Z 15/26 wins above or at the cutoff and 0/55 below. For tokens the counts are 12/20 and 0/40. Inferring the cutoff from the completed pool would use information unavailable to an evaluator starting a new benchmark.

\begin{table}[H]
\centering\smalltab
\caption{Attempt-matched Z gains (\%) against the expanded oracle at depth $N=10{,}000$. Zero is the percentage of questions with no recorded success. The first two rows belong to the original analysis. Remaining rows are the additional replay.}\label{tab:deep}
\begin{tabular}{llrrrr}\toprule
Benchmark&Model&Zero&$K=128$&256&512\\\midrule
MiniF2F-MATH & Llama 3 70B Instruct & 48.46 & $+8.61$ & $+6.16$ & $+2.38$\\
MiniF2F-MATH & Llama 3 8B Instruct & 51.54 & $+16.76$ & $+13.30$ & $+5.44$\\
\midrule
CodeContests & Gemma 7B & 73.57 & $+8.41$ & $+5.66$ & $+6.06$\\
CodeContests & Gemma 2B & 92.86 & $+10.95$ & $+6.52$ & $+7.85$\\
CodeContests & Llama 3 70B Instruct & 62.14 & $+10.28$ & $+8.23$ & $+5.71$\\
CodeContests & Llama 3 8B Instruct & 76.43 & $+9.67$ & $+6.22$ & $+6.27$\\
CodeContests & Llama 3 8B & 78.57 & $+9.00$ & $+5.93$ & $+6.30$\\
GSM8K & Llama 3 70B Instruct & 0.0 & $-5.58$ & $-4.66$ & $-50.34$\\
GSM8K & Llama 3 8B Instruct & 0.0 & $-10.59$ & $-5.77$ & $-74.28$\\
MATH & Llama 3 70B Instruct & 1.56 & $-23.17$ & $-12.15$ & $-52.29$\\
MATH & Llama 3 8B Instruct & 1.56 & $-21.43$ & $-13.70$ & $-49.98$\\
\bottomrule\end{tabular}
\end{table}

\paragraph{Refitting both designs on the full pool.}
We refit \eqref{eq:convex} to observed count probabilities at U's actual budget on the eleven new low-budget pools, three GSM8K Platinum pools and two MiniF2F pools. This produced 8/26 attempt wins and 2/11 token wins over the expanded oracle, with medians $-1.21\%$ and $-1.03\%$. At $K=512$ the resulting MiniF2F gains were 12.63\% and 10.70\% for 70B and 8B. These feasible numerical solutions measure attainable performance with privileged information. They do not bound the best possible gain from above.

\subsection{Earlier sampling rules}\label{app:earlydiag}
In the initial 22-pool study in Appendix~\ref{app:history}, the median attempt-matched RMSE reductions relative to optimized batched first success were $20.76\%$ for $r=4$ and $24.90\%$ for $r=7$. We evaluated this reference by endpoint probabilities.

\paragraph{From fixed counts to switching.}
An earlier full monotone design under a uniform prior, at budgets determined by the prior choice of $r$, improved on the fixed-count envelope by 1.17\% on attempts (49/55) and 6.51\% on tokens (28/28). The corresponding gains relative to the joint oracle were $-0.12\%$ and $-0.28\%$. On the nine deeper AIME pools across three depths, the corresponding median output-token gain over fixed counts was only 0.46\% for full monotone and 0.26\% for two levels. These results motivated testing smaller budgets.

\paragraph{Frozen two-level lotteries.}
For this experiment we keep the schedule identity and use \eqref{eq:end}. At $K=128$ the probabilities of the second schedule in Table~\ref{tab:policies} are approximately 0.77920346, 0.74551167 and 0.52682519 for $B_2,B_3,B_4$. These budgets are prior averages. At $B_4$, the P00--P10 pools actually required between 9.90 and 110.16 attempts per question. Table~\ref{tab:low} compares against two oracle families at these realized expected costs.

\begin{table}[H]
\centering\smalltab
\caption{Frozen two-level lotteries on P00--P10. Median adjusted RMSE gains in percent. The win count is against the restricted oracle.}\label{tab:low}
\begin{tabular}{lrrrcrrc}\toprule
&\multicolumn{3}{c}{Attempts}& &\multicolumn{3}{c}{Output tokens}\\
Budget&Fixed&Restricted& Wins&&Fixed&Restricted& Wins\\\midrule
$B_2$&12.83&$-0.41$&4/11&&17.80&1.52&8/11\\
$B_3$&4.89&1.64&8/11&&8.23&2.66&8/11\\
$B_4$&4.13&1.26&9/11&&6.41&2.29&10/11\\\bottomrule
\end{tabular}
\end{table}

Deleting each of ten question-hash folds in turn gave median token gains of 2.22--2.69\% against the restricted oracle at $B_4$. P01 lost in every split. Removing the P00 overlap from P08 changed its gain from 4.29\% to 4.27\%. These checks measure sensitivity to question composition. They share most observations.

At $B_4$, the tagged two-level rule against the restricted family gave median token gains of 0.015\% (15/27) on deeper AIME and 3.43\% (6/6) on the HMMT and LiveCodeBench pools with 256 samples. Median attempt gains were 3.68\% (6/6) on the two Llama MATH pools and $-4.90\%$ (10/27) on the nine older pools. All fifteen CodeContests settings lost. At $K=64$ the 16 shallow pools gave 0.46\% on tokens (14/16).

On R0--R2 the $B_4$ attempt gains against that family were 3.53\%, 6.06\% and 7.12\% at $K=128,256,512$. On R70 and R8 the corresponding medians were $-5.35\%$, $-14.58\%$ and $-19.69\%$, with no wins. These difficult cases motivated the separate Z design. The tagged two-level results and the main U and Z results use different sampling laws and different comparator sets. Their gains cannot be subtracted to estimate a treatment effect.

\paragraph{A separate check against batched first hits.}
For $K=64$ we also used the nine older pools to define empirical i.i.d.\ laws $p_i=s_i/10{,}000$. At the expected cost of $r=4$, exact rational arithmetic certifies a positive advantage for this rule over the best mixture of common batched first-hit schedules on all nine laws and on five homogeneous examples ($p=0.001,0.01,0.1,0.5,0.9$). For each case we verified a nonnegative price by the checkpoint recursion in Appendix~\ref{app:oracle}. Subtracting the price times the budget from the minimum penalized risk gives a lower bound on comparator risk. The smallest certified margin on the nine laws is above $5.75\times10^{-5}$ squared percentage points. These are examples under specified probability laws.

\subsection{Implementation and cost matching}\label{app:oracle}
\paragraph{Fixed counts, prefixes and checkpoints.}
A forced prefix of length $b$ with final threshold $j$ is $(b,K,j)$. A one-unit drop has $i=j+1$. Taking the lower hull of all costs and risks permits interpolation at a policy budget. A batch plan checks at a sequence of common endpoints ending in $K$. If the previous check at $u$ was all failures and the first positive batch ends at $t$ with $c$ successes, its conditional indicator mean is zero up to $u$, one from $t$ onwards, and $1-\bin{t-k}c/\bin{t-u}c$ for $u<k<t$. Conditional on $S_t=c$, the event that all hits were in the batch has probability $\bin{t-u}c/\bin tc$. The reduction in indicator variance is the event probability times the conditional Bernoulli variance, summed over $c$ and averaged over the grid. The expected number of draws for this edge is $(t-u)\Prob(S_u=0)$. At each price a longest-path recursion over $0\le u<t\le K$ optimizes the sum of reductions minus priced costs. Expected token edge costs use the conditional mean of a remaining draw after $u$ failures.

\paragraph{Pilot with randomized continuation.}
Let $Q_j=m^{-1}\sum_i F_{i,j}$, with $Q_0=1$. At prefix length $b$ use the subset estimator for $k\le b$. For $k>b$ return one on a pilot hit. On a pilot miss draw $I\sim\mathrm{Bernoulli}(\pi)$ independently and use
\[
 a_k+\frac{I}{\pi}(\ind\{J\le k\}-a_k),\qquad
 a_k=1-Q_k/Q_b.
\]
Only if $I=1$ is the suffix sampled until first success or $K$. A zero-probability branch can use any fixed control. Conditional expectation over $I$ recovers the indicator. Averaged over questions, additional variance for $k>b$ equals $(\pi^{-1}-1)Q_k(1-Q_k/Q_b)$. The control minimizes this quantity among common constants. Averaging the coefficient over the grid gives $a$. With remaining expected first-hit cost $b'$ after weighting by pilot failure, the price-optimal $\pi$ is $\min(1,\sqrt{a/(\lambda b')})$ with endpoint conventions. We check all $b=0,\ldots,K$.

\paragraph{Arbitrary first-hit survival.}
With $s_j=\Prob(D\ge j)$ and first-hit stopping, the second moment averaged over questions and grid equals $\sum_{j=1}^K a_j/s_j$, where $a_j=(Q_{j-1}-Q_j)|\{k\in\D:k\ge j\}|/L$. Expected cost is $\sum_j b_js_j$ with $b_j=Q_{j-1}$ for attempts, or the corresponding expected token contribution. For a given price, adjacent blocks violating decreasing $a_j/b_j$ are pooled by adding their numerators and denominators. The optimum on each pooled block is the clipped square root of its pooled ratio divided by the price under the root. This follows from the convex first-order conditions with monotonicity constraints. We allow lotteries with zero initial draws in this comparator. Floors $10^{-10}$ for the pilot and $10^{-12}$ for first-hit survival keep weights finite. Zero-cost tails can be completed with a nonincreasing survival sequence.

\paragraph{Envelope.}
At a common price choose the least risk plus priced cost among the families. Bisection on price and interpolation of supporting solutions match expected cost. This operation compares against mixtures retaining the family mark. There is no claim that this set exhausts unbiased estimates. In particular, an oracle optimized over all jointly censored and conditioned designs would include the proposed family itself. All oracle calculations outside the integer certificates are numerical.
\clearpage
\subsection{Results by pool and depth}\label{app:detail}
Expected draws per question and adjusted curve RMSE (percentage points) are shown for each policy. The last four columns give percentage reductions against the expanded oracle at the respective policy's cost. A dash indicates missing lengths. Abbreviations follow Appendix~\ref{app:data}. CC denotes CodeContests, L3 denotes Llama 3 and i indicates instruction tuning for L3. R1-Q denotes the distilled Qwen models. The final 27 rows form the extension.
\begin{center}\small\setlength{\tabcolsep}{2.4pt}\renewcommand{\arraystretch}{1.11}
\begin{tabular*}{\linewidth}{@{\extracolsep{\fill}}lrrrrrrrrr@{}}\toprule
&&\multicolumn{2}{c}{Draws}&\multicolumn{2}{c}{RMSE}&\multicolumn{2}{c}{Gain, draws}&\multicolumn{2}{c}{Gain, tokens}\\
Pool&$K$&U&Z&U&Z&U&Z&U&Z\\\midrule
AIME23 P & 128 & 112.4 & 94.6 & 1.960 & 2.184 & $-0.98$ & $+7.38$ & $-0.85$ & $+5.47$\\
AIME23 Q & 128 & 110.8 & 95.9 & 2.042 & 2.292 & $-0.96$ & $+6.31$ & $-1.02$ & $+3.89$\\
AIME23 T & 128 & 72.7 & 75.3 & 1.549 & 1.369 & $-1.59$ & $+2.42$ & $-3.78$ & $+5.17$\\
AIME23 P & 256 & 218.4 & 202.2 & 2.080 & 2.181 & $-1.21$ & $+5.47$ & $-1.10$ & $+2.81$\\
AIME24 P & 128 & 110.5 & 100.0 & 2.551 & 2.894 & $-0.78$ & $-0.23$ & $-1.00$ & $+0.14$\\
AIME23 Q & 256 & 210.9 & 206.5 & 2.100 & 2.094 & $-2.07$ & $+1.65$ & $-1.76$ & $-1.75$\\
AIME23 T & 256 & 135.8 & 144.3 & 1.441 & 1.136 & $-5.01$ & $+3.51$ & $-8.05$ & $+3.32$\\
AIME24 P & 256 & 205.5 & 212.3 & 2.510 & 2.547 & $-1.90$ & $-7.24$ & $-2.42$ & $-6.87$\\
AIME24 Q & 128 & 100.8 & 99.6 & 2.655 & 2.967 & $-0.93$ & $-11.32$ & $-1.07$ & $-6.50$\\
\midrule
AIME24 Q & 256 & 181.8 & 204.2 & 2.559 & 2.514 & $-2.16$ & $-11.16$ & $-2.52$ & $-10.20$\\
AIME24 T & 128 & 65.8 & 71.6 & 2.366 & 2.557 & $-0.93$ & $-16.54$ & $-1.41$ & $-14.35$\\
AIME23 Q & 512 & 400.5 & 318.9 & 2.160 & 2.755 & $-3.28$ & $-0.27$ & $-2.44$ & $-1.82$\\
AIME23 P & 512 & 418.8 & 315.8 & 2.115 & 2.881 & $-2.12$ & $+1.47$ & $-1.92$ & $+0.10$\\
AIME24 T & 256 & 114.5 & 138.9 & 2.268 & 2.164 & $-2.27$ & $-11.77$ & $-2.84$ & $-11.76$\\
AIME26 P & 128 & 115.7 & 98.3 & 2.234 & 2.554 & $-0.40$ & $+4.17$ & $-0.32$ & $+3.03$\\
AIME26 P & 256 & 222.2 & 208.8 & 2.291 & 2.425 & $-1.02$ & $+2.47$ & $-0.80$ & $+0.12$\\
AIME23 T & 512 & 258.0 & 269.5 & 1.399 & 1.318 & $-9.07$ & $-14.84$ & $-12.03$ & $-0.26$\\
AIME26 Q & 128 & 110.6 & 101.4 & 2.683 & 3.071 & $-0.78$ & $-2.88$ & $-0.85$ & $-3.16$\\
\midrule
AIME26 Q & 256 & 202.7 & 215.3 & 2.691 & 2.713 & $-1.83$ & $-8.59$ & $-1.88$ & $-8.79$\\
AIME26 T & 128 & 66.0 & 69.6 & 2.007 & 2.055 & $-0.93$ & $-9.70$ & $-1.26$ & $-5.83$\\
AIME26 T & 256 & 121.0 & 132.6 & 1.964 & 1.897 & $-2.04$ & $-8.43$ & $-2.60$ & $-7.69$\\
AIME24 Q & 512 & 321.6 & 308.4 & 2.486 & 3.030 & $-3.82$ & $-18.94$ & $-4.95$ & $-11.32$\\
AIME25 Q3 14b & 64 & 21.8 & 28.5 & 1.744 & 1.688 & $-3.36$ & $-17.89$ & $-2.23$ & $-16.34$\\
AIME25 Q3 8b & 64 & 24.5 & 32.2 & 1.554 & 1.301 & $-6.00$ & $-21.75$ & $-4.33$ & $-18.77$\\
AIME25 R1-Q14b & 64 & 24.2 & 31.8 & 1.794 & 1.684 & $-2.57$ & $-15.21$ & $-1.70$ & $-13.33$\\
AIME24 T & 512 & 194.9 & 263.3 & 2.123 & 2.508 & $-4.45$ & $-53.02$ & $-5.09$ & $-45.23$\\
AIME25 R1-Q7b & 64 & 31.1 & 34.2 & 1.843 & 1.993 & $-1.95$ & $-19.83$ & $-1.17$ & $-13.86$\\
\midrule
AIME24 P & 512 & 372.8 & 319.1 & 2.379 & 3.067 & $-3.59$ & $-5.74$ & $-4.58$ & $-6.65$\\
GPQA Q3 8b & 64 & 19.1 & 30.1 & 0.768 & 0.753 & $-3.96$ & $-24.56$ & $-3.08$ & $-24.67$\\
GPQA Q3 14b & 64 & 18.4 & 28.5 & 0.742 & 0.733 & $-4.49$ & $-22.39$ & $-3.01$ & $-22.28$\\
GPQA R1-Q14b & 64 & 20.9 & 34.0 & 0.832 & 0.823 & $-3.29$ & $-27.86$ & $-2.61$ & $-28.01$\\
GPQA R1-Q7b & 64 & 24.7 & 40.2 & 1.090 & 1.151 & $-2.27$ & $-26.96$ & $-2.01$ & $-26.91$\\
AIME26 P & 512 & 417.4 & 319.9 & 2.329 & 3.125 & $-2.08$ & $-0.42$ & $-1.60$ & $-1.51$\\
AIME26 Q & 512 & 365.9 & 319.7 & 2.811 & 3.529 & $-3.11$ & $-9.89$ & $-2.97$ & $-10.95$\\
HMMT25 Q3.5 4B & 128 & 38.5 & 63.8 & 2.116 & 1.962 & $-1.25$ & $-20.46$ & $-1.35$ & $-20.42$\\
HMMT25 GPT-OSS 20B & 128 & 23.0 & 46.5 & 1.533 & 1.117 & $-1.08$ & $-17.54$ & $-2.55$ & $-19.34$\\
\bottomrule\end{tabular*}\end{center}
\clearpage
\noindent\textbf{Results by pool and depth (continued)}\par\smallskip\noindent Each policy has its own cost. Positive gains favor the policy over the expanded oracle. A dash indicates that the source lacks output lengths.
\begin{center}\small\setlength{\tabcolsep}{2.4pt}\renewcommand{\arraystretch}{1.11}
\begin{tabular*}{\linewidth}{@{\extracolsep{\fill}}lrrrrrrrrr@{}}\toprule
&&\multicolumn{2}{c}{Draws}&\multicolumn{2}{c}{RMSE}&\multicolumn{2}{c}{Gain, draws}&\multicolumn{2}{c}{Gain, tokens}\\
Pool&$K$&U&Z&U&Z&U&Z&U&Z\\\midrule
HMMT Feb Q3 14b & 64 & 31.5 & 35.6 & 1.752 & 1.656 & $-3.06$ & $-10.98$ & $-2.53$ & $-8.42$\\
HMMT Feb R1-Q14b & 64 & 32.4 & 41.6 & 2.945 & 3.292 & $-1.84$ & $-25.98$ & $-1.52$ & $-25.43$\\
HMMT25 Gemma4 E4B & 128 & 58.8 & 79.2 & 2.223 & 2.188 & $-1.35$ & $-23.12$ & $-1.24$ & $-23.93$\\
HMMT Feb R1-Q7b & 64 & 37.9 & 45.5 & 2.890 & 3.032 & $-2.16$ & $-18.76$ & $-1.95$ & $-17.68$\\
HMMT Feb Q3 8b & 64 & 35.8 & 38.3 & 2.496 & 2.734 & $-1.07$ & $-15.28$ & $-0.87$ & $-14.37$\\
LCB131 Gemma4 E4B & 128 & 40.0 & 52.5 & 0.797 & 0.779 & $-1.23$ & $-19.01$ & $-1.36$ & $-16.73$\\
LCB175 Q3 14b & 64 & 37.6 & 46.1 & 0.939 & 0.889 & $-3.56$ & $-19.62$ & $-5.68$ & $-2.99$\\
LCB175 R1-Q14b & 64 & 35.6 & 40.0 & 0.846 & 0.859 & $-1.75$ & $-14.94$ & $-1.61$ & $-1.90$\\
LCB131 Q3.5 4B & 128 & 40.1 & 62.3 & 0.924 & 0.832 & $-1.28$ & $-20.87$ & $-2.46$ & $-20.68$\\
\midrule
LCB175 Q3 8b & 64 & 39.0 & 41.6 & 0.741 & 0.726 & $-2.33$ & $-10.61$ & $-4.77$ & $+6.68$\\
LCB131 GPT-OSS 20B & 128 & 26.8 & 42.8 & 0.794 & 0.757 & $-0.99$ & $-19.30$ & $-2.39$ & $-19.38$\\
LCB175 R1-Q7b & 64 & 37.7 & 36.6 & 0.707 & 0.744 & $-2.56$ & $-2.08$ & $-1.58$ & $+7.17$\\
MATH Llama 3 & 128 & 62.9 & 89.2 & 0.575 & 0.544 & $-1.44$ & $-20.96$ & -- & --\\
MATH Llama 3.1 & 128 & 44.3 & 64.6 & 0.449 & 0.391 & $-1.24$ & $-17.33$ & -- & --\\
P00 & 128 & 26.0 & 52.7 & 0.465 & 0.407 & $-1.13$ & $-19.94$ & $-2.33$ & $-19.79$\\
MATH Llama 3.1 & 256 & 73.7 & 107.5 & 0.415 & 0.312 & $-2.20$ & $-8.73$ & -- & --\\
P01 & 128 & 110.2 & 104.8 & 2.313 & 2.518 & $-1.30$ & $-3.51$ & $-1.02$ & $-5.69$\\
MATH Llama 3 & 256 & 103.5 & 160.2 & 0.527 & 0.413 & $-2.80$ & $-12.67$ & -- & --\\
\midrule
P02 & 128 & 105.4 & 104.1 & 2.392 & 2.625 & $-1.27$ & $-9.06$ & $-1.43$ & $-11.74$\\
P03 & 128 & 75.3 & 76.8 & 1.572 & 1.535 & $-1.39$ & $-3.99$ & $-1.44$ & $+2.87$\\
P04 & 128 & 13.3 & 33.6 & 0.200 & 0.152 & $-1.24$ & $-16.52$ & $-0.93$ & $-16.81$\\
P05 & 128 & 9.9 & 24.9 & 0.169 & 0.133 & $-0.92$ & $-14.27$ & $-0.72$ & $-14.37$\\
AIME26 T & 512 & 219.2 & 258.2 & 1.935 & 2.340 & $-3.59$ & $-45.06$ & $-4.27$ & $-34.86$\\
P07 & 128 & 35.5 & 62.2 & 0.162 & 0.151 & $-1.18$ & $-20.73$ & $-1.71$ & $-20.36$\\
P08 & 128 & 28.0 & 52.3 & 0.145 & 0.131 & $-1.09$ & $-20.23$ & $-1.87$ & $-20.09$\\
P06 & 128 & 11.0 & 26.6 & 0.165 & 0.130 & $-1.74$ & $-18.21$ & $-1.31$ & $-18.16$\\
P09 & 128 & 22.3 & 44.7 & 0.127 & 0.109 & $-1.28$ & $-19.99$ & $-1.40$ & $-19.86$\\
\midrule
R0 & 128 & 29.8 & 68.9 & 0.345 & 0.291 & $-1.44$ & $-21.89$ & -- & --\\
P10 & 128 & 11.8 & 25.2 & 0.227 & 0.189 & $-3.71$ & $-17.31$ & $-1.15$ & $-16.38$\\
R1 & 128 & 29.5 & 68.9 & 0.343 & 0.286 & $-1.44$ & $-21.63$ & -- & --\\
MATH Llama 3 & 512 & 174.0 & 264.8 & 0.483 & 0.441 & $-4.69$ & $-42.41$ & -- & --\\
R0 & 256 & 37.8 & 102.4 & 0.310 & 0.214 & $-2.41$ & $-13.04$ & -- & --\\
R2 & 128 & 47.8 & 99.5 & 0.431 & 0.395 & $-1.56$ & $-24.90$ & -- & --\\
R1 & 256 & 37.3 & 101.8 & 0.309 & 0.212 & $-2.39$ & $-12.71$ & -- & --\\
R70 & 128 & 83.4 & 82.0 & 0.721 & 0.671 & $-2.10$ & $+8.61$ & -- & --\\
R2 & 256 & 62.8 & 163.1 & 0.387 & 0.280 & $-2.82$ & $-14.86$ & -- & --\\
\bottomrule\end{tabular*}\end{center}
\clearpage
\noindent\textbf{Results by pool and depth (continued)}\par\smallskip\noindent Each policy has its own cost. Positive gains favor the policy over the expanded oracle. A dash indicates that the source lacks output lengths.
\begin{center}\small\setlength{\tabcolsep}{2.4pt}\renewcommand{\arraystretch}{1.11}
\begin{tabular*}{\linewidth}{@{\extracolsep{\fill}}lrrrrrrrrr@{}}\toprule
&&\multicolumn{2}{c}{Draws}&\multicolumn{2}{c}{RMSE}&\multicolumn{2}{c}{Gain, draws}&\multicolumn{2}{c}{Gain, tokens}\\
Pool&$K$&U&Z&U&Z&U&Z&U&Z\\\midrule
R70 & 256 & 157.7 & 162.8 & 0.676 & 0.553 & $-5.94$ & $+6.16$ & -- & --\\
MATH Llama 3.1 & 512 & 127.4 & 235.3 & 0.387 & 0.340 & $-4.27$ & $-47.09$ & -- & --\\
R8 & 128 & 81.9 & 80.8 & 0.628 & 0.482 & $-10.92$ & $+16.76$ & -- & --\\
R8 & 256 & 155.7 & 160.2 & 0.579 & 0.379 & $-26.40$ & $+13.30$ & -- & --\\
R0 & 512 & 46.8 & 220.6 & 0.279 & 0.202 & $-3.63$ & $-53.93$ & -- & --\\
R70 & 512 & 302.0 & 283.5 & 0.643 & 0.646 & $-10.19$ & $+2.38$ & -- & --\\
R2 & 512 & 79.7 & 252.3 & 0.347 & 0.273 & $-4.06$ & $-47.06$ & -- & --\\
R1 & 512 & 46.4 & 220.0 & 0.279 & 0.203 & $-3.67$ & $-51.44$ & -- & --\\
R8 & 512 & 301.9 & 281.3 & 0.544 & 0.421 & $-34.15$ & $+5.44$ & -- & --\\
\midrule
CC Gemma 7B & 128 & 122.4 & 98.1 & 0.598 & 0.655 & $-5.20$ & $+8.41$ & -- & --\\
CC Gemma 2B & 128 & 127.7 & 97.3 & 0.312 & 0.365 & $-3.62$ & $+10.95$ & -- & --\\
CC L3 70Bi & 128 & 108.6 & 93.5 & 0.682 & 0.708 & $-5.41$ & $+10.28$ & -- & --\\
CC L3 70Bi & 256 & 210.2 & 199.4 & 0.675 & 0.620 & $-8.25$ & $+8.23$ & -- & --\\
CC Gemma 7B & 256 & 241.5 & 214.7 & 0.628 & 0.641 & $-5.67$ & $+5.66$ & -- & --\\
CC Gemma 2B & 256 & 254.5 & 217.2 & 0.327 & 0.346 & $-6.65$ & $+6.52$ & -- & --\\
CC L3 8Bi & 128 & 121.2 & 96.8 & 0.597 & 0.658 & $-5.96$ & $+9.67$ & -- & --\\
CC L3 8B & 128 & 123.0 & 97.6 & 0.576 & 0.640 & $-5.05$ & $+9.00$ & -- & --\\
CC L3 8B & 256 & 242.6 & 214.4 & 0.599 & 0.612 & $-6.21$ & $+5.93$ & -- & --\\
\midrule
CC L3 8Bi & 256 & 238.5 & 213.5 & 0.612 & 0.607 & $-7.75$ & $+6.22$ & -- & --\\
GSM8K L3 70Bi & 128 & 7.1 & 18.6 & 0.306 & 0.211 & $-0.17$ & $-5.58$ & -- & --\\
CC Gemma 2B & 512 & 506.8 & 336.4 & 0.343 & 0.460 & $-9.56$ & $+7.85$ & -- & --\\
CC Gemma 7B & 512 & 475.1 & 330.0 & 0.645 & 0.853 & $-6.46$ & $+6.06$ & -- & --\\
GSM8K L3 8Bi & 128 & 10.4 & 29.5 & 0.565 & 0.383 & $-0.87$ & $-10.59$ & -- & --\\
GSM8K L3 70Bi & 256 & 8.7 & 19.6 & 0.291 & 0.218 & $-0.09$ & $-4.66$ & -- & --\\
GSM8K L3 8Bi & 256 & 12.0 & 33.0 & 0.506 & 0.322 & $-1.07$ & $-5.77$ & -- & --\\
MATH L3 70Bi & 128 & 30.5 & 60.6 & 0.969 & 0.862 & $-1.34$ & $-23.17$ & -- & --\\
CC L3 70Bi & 512 & 408.7 & 315.3 & 0.680 & 0.796 & $-9.42$ & $+5.71$ & -- & --\\
\midrule
CC L3 8Bi & 512 & 468.5 & 329.6 & 0.618 & 0.791 & $-9.18$ & $+6.27$ & -- & --\\
MATH L3 8Bi & 128 & 48.6 & 80.7 & 1.178 & 1.128 & $-1.32$ & $-21.43$ & -- & --\\
MATH L3 70Bi & 256 & 42.2 & 94.6 & 0.884 & 0.640 & $-2.34$ & $-12.15$ & -- & --\\
MATH L3 8Bi & 256 & 74.1 & 134.2 & 1.087 & 0.898 & $-2.63$ & $-13.70$ & -- & --\\
GSM8K L3 70Bi & 512 & 10.8 & 182.9 & 0.284 & 0.246 & $-0.24$ & $-50.34$ & -- & --\\
CC L3 8B & 512 & 477.6 & 330.8 & 0.618 & 0.809 & $-7.37$ & $+6.30$ & -- & --\\
MATH L3 70Bi & 512 & 59.4 & 221.3 & 0.811 & 0.661 & $-3.95$ & $-52.29$ & -- & --\\
GSM8K L3 8Bi & 512 & 13.3 & 187.7 & 0.459 & 0.252 & $-1.25$ & $-74.28$ & -- & --\\
MATH L3 8Bi & 512 & 112.3 & 244.4 & 1.009 & 0.991 & $-4.54$ & $-49.98$ & -- & --\\
\bottomrule\end{tabular*}\end{center}


\clearpage
\begin{thebibliography}{99}
\small\raggedright\setlength{\itemsep}{2pt}\setlength{\parsep}{0pt}
\bibitem{brown} B. Brown, J. Juravsky, R. Ehrlich, R. Clark, Q. V. Le, C. R\'e and A. Mirhoseini. Large language monkeys: Scaling inference compute with repeated sampling. 2024. \ax{2407.21787}.
\bibitem{schaeffer} R. Schaeffer et al. How do large language monkeys get their power (laws)? \emph{ICML}, PMLR 267, 53132--53176, 2025. \href{https://proceedings.mlr.press/v267/schaeffer25a.html}{Proceedings}; \ax{2502.17578}.
\bibitem{levi} N. Itzhak Levi. A simple model of inference scaling laws. \emph{ICML}, PMLR 267, 33984--33998, 2025. \href{https://proceedings.mlr.press/v267/levi25a.html}{Proceedings}.
\bibitem{snell} C. Snell, J. Lee, K. Xu and A. Kumar. Scaling LLM test-time compute optimally can be more effective than scaling parameters for reasoning. \emph{ICLR}, 2025. \ax{2408.03314}.
\bibitem{morecalls} L. Chen et al. Are more LLM calls all you need? Towards the scaling properties of compound AI systems. \emph{NeurIPS}, 2024. \doi{10.52202/079017-1455}; \ax{2403.02419}.
\bibitem{kazdan} J. Kazdan, C. Sullivan, R. Schaeffer, Y. Allouah, K. Yu, N. Levi and S. Koyejo. Efficient prediction of pass@$k$ scaling in large language models. \emph{Advances in Neural Information Processing Systems}, 2026. \href{https://arxiv.org/abs/2510.05197v2}{arXiv:2510.05197v2}; \href{https://openreview.net/forum?id=kSIarHMFfh}{OpenReview}.
\bibitem{tironi} G. Tironi, F. Maia Polo and D. Mesquita. Few trials, many metrics: Beta mixtures for low-budget AI evaluation. 2026. \ax{2611.00474}.
\bibitem{sarkar} S. (Neel) Sarkar and S. Baichoo. Cheap to draw, expensive to trust: Certifying test-time scaling curves. 2026. \ax{2609.40190}.
\bibitem{singh} P. Singh and P. Singh. What fixed-rollout pass@$k$ evaluations can identify. 2026. \ax{2609.09245}.
\bibitem{zhang} J. Zhang, X. Wen and Y. Chen. Statistical limits and adaptive estimation of pass@$N$. 2026. \ax{2612.08876}.
\bibitem{boyd} S. Boyd and L. Vandenberghe. \emph{Convex Optimization}. Cambridge University Press, 2004. \doi{10.1017/CBO9780511804441}.
\bibitem{rein} D. Rein et al. GPQA: a graduate-level Google-proof Q\&A benchmark. \emph{COLM}, 2024. \ax{2311.12022}.
\bibitem{lcb} N. Jain et al. LiveCodeBench: holistic and contamination free evaluation of large language models for code. \emph{ICLR}, 2025. \ax{2403.07974}.
\bibitem{hendrycks} D. Hendrycks et al. Measuring mathematical problem solving with the MATH dataset. \emph{NeurIPS Datasets and Benchmarks}, 2021. \ax{2103.03874}.
\bibitem{cobbe} K. Cobbe et al. Training verifiers to solve math word problems. 2021. \ax{2110.14168}.
\bibitem{platinum} J. Vendrow, E. Vendrow, S. Beery and A. Madry. Do large language model benchmarks test reliability? 2025. \ax{2502.03461}.
\bibitem{minif2f} K. Zheng, J. M. Han and S. Polu. miniF2F: a cross-system benchmark for formal Olympiad-level mathematics. \emph{ICLR}, 2022. \ax{2109.00110}.
\bibitem{alphacode} Y. Li et al. Competition-level code generation with AlphaCode. \emph{Science}, 378:1092--1097, 2022. \doi{10.1126/science.abq1158}.
\bibitem{gptoss} OpenAI. gpt-oss-120b \& gpt-oss-20b model card. 2025. \ax{2508.10925}.
\bibitem{qwen3} A. Yang et al. Qwen3 technical report. 2025. \ax{2505.09388}.
\bibitem{llama3} A. Grattafiori et al. The Llama 3 herd of models. 2024. \ax{2407.21783}.
\bibitem{em} A. P. Dempster, N. M. Laird and D. B. Rubin. Maximum likelihood from incomplete data via the EM algorithm. \emph{Journal of the Royal Statistical Society: Series B}, 39:1--22, 1977. \doi{10.1111/j.2517-6161.1977.tb01600.x}.
\bibitem{bic} G. Schwarz. Estimating the dimension of a model. \emph{Annals of Statistics}, 6:461--464, 1978. \doi{10.1214/aos/1176344136}.
\bibitem{chen} M. Chen et al. Evaluating large language models trained on code. 2021. \ax{2107.03374}.
\bibitem{han} H. Han et al. On sample-efficient code generation. \emph{EMNLP Industry Track}, 2023. \href{https://aclanthology.org/2023.emnlp-industry.73/}{ACL Anthology}.
\bibitem{wang} X. Wang et al. Self-consistency improves chain of thought reasoning in language models. \emph{ICLR}, 2023. \ax{2203.11171}.
\bibitem{aggarwal} P. Aggarwal et al. Let's sample step by step: adaptive-consistency for efficient reasoning and coding with LLMs. \emph{EMNLP}, 2023. \ax{2305.11860}.
\bibitem{blackwell} D. Blackwell. Conditional expectation and unbiased sequential estimation. \emph{Annals of Mathematical Statistics}, 18:105--110, 1947. \doi{10.1214/aoms/1177730497}.
\bibitem{degroot} M. H. DeGroot. Unbiased sequential estimation for binomial populations. \emph{Annals of Mathematical Statistics}, 30:80--101, 1959. \doi{10.1214/aoms/1177706361}.
\bibitem{wasan} M. T. Wasan. Sequential optimum procedures for unbiased estimation of a binomial parameter. \emph{Technometrics}, 6:259--271, 1964. \doi{10.1080/00401706.1964.10490183}.
\bibitem{jung} S.-H. Jung and K. M. Kim. On the estimation of the binomial probability in multistage clinical trials. \emph{Statistics in Medicine}, 23:881--896, 2004. \doi{10.1002/sim.1653}.
\bibitem{medin} S. C. Medin, J. Murray-Bruce, D. Casta\~n\'on and V. K. Goyal. Beyond binomial and negative binomial: Adaptation in Bernoulli parameter estimation. 2018. \ax{1809.08801}.
\bibitem{lehmann} E. L. Lehmann and G. Casella. \emph{Theory of Point Estimation}, 2nd ed. Springer, 1998. \doi{10.1007/b98854}.
\bibitem{ht} D. G. Horvitz and D. J. Thompson. A generalization of sampling without replacement from a finite universe. \emph{Journal of the American Statistical Association}, 47:663--685, 1952. \doi{10.1080/01621459.1952.10483446}.
\bibitem{thompson} S. K. Thompson. Adaptive cluster sampling. \emph{Journal of the American Statistical Association}, 85:1050--1059, 1990. \doi{10.1080/01621459.1990.10474975}.
\bibitem{bowden} J. Bowden and L. Trippa. Unbiased estimation for response adaptive clinical trials. \emph{Statistical Methods in Medical Research}, 26:2376--2388, 2017. \doi{10.1177/0962280215597716}.
\end{thebibliography}
\end{document}